\documentclass[10pt,twocolumn,letterpaper]{article}

\usepackage[pagenumbers]{cvpr} 

\usepackage{tabularx}

\definecolor{cvprblue}{rgb}{0.21,0.49,0.74}
\usepackage[breaklinks,colorlinks,allcolors=cvprblue]{hyperref}

\newcommand{\modalityscore}[2]{#1\,{\scriptsize\ensuremath{\pm #2}}}
\newcommand{\recurrentcell}[2]{#1\,{\scriptsize\ensuremath{\pm #2}}}

\def\confName{CVPR}
\def\confYear{2027}

\title{EgoNavFlow: Generative Egocentric Forecasting for Indoor Wayfinding}

\author{
\normalfont\fontsize{11}{13}\selectfont
\begin{tabular}{@{}c@{}}
Lin Che$^{1}$ \quad
Ming Yan$^{1}$ \quad
Elina Scheiring$^{1}$ \quad
Yiwei Wang$^{1}$\\
Konrad Schindler$^{1}$ \quad
Xi Wang$^{1,2}$ \quad
Martin Raubal$^{1}$ \quad
Peter Kiefer$^{1}$\\[2pt]
{\normalsize
$^{1}$ETH Zurich, Switzerland \qquad
$^{2}$Ulm University, Germany}
\end{tabular}
}

\makeatletter
\patchcmd{\@maketitle}
    {\vspace*{12pt}}
    {\vspace*{8pt}}
    {}{}
\patchcmd{\@maketitle}
    {\vspace*{24pt}}
    {\vspace*{12pt}}
    {}{}
\makeatother

\begin{document}
\maketitle

\addtocontents{toc}{\protect\setcounter{tocdepth}{-2}}

\begin{abstract}
Anticipating human movement from first-person observations can support navigation assistance, augmented reality, and human-robot interaction. During wayfinding, different task goals and environments can lead to varied search strategies and multiple plausible future movements. However, many existing forecasting schemes predict only a single future. We propose {\bf\itshape EgoNavFlow}, which fuses first-person video, eye gaze, and past head poses into multimodal context and uses conditional flow matching to model a distribution over future sequences of head poses. To address the scarcity of data for wayfinding tasks, we introduce the Egocentric Indoor Wayfinding (EIW) Dataset, comprising 16.5 hours of multimodal recordings across 12 everyday wayfinding task types, ranging from familiar-route navigation to self-directed searches for rooms and objects. A recurrent extension summarizes observations across successive windows to provide historical context during streaming prediction. Experiments on EIW and on the EgoTraj navigation dataset show that EgoNavFlow outperforms the evaluated baselines, while recurrent conditioning provides complementary gains across forecasting models. Project page: \url{https://lin102.github.io/egonavflow/}.
\end{abstract}

\begin{figure}[t]
    \centering
    \includegraphics[width=\linewidth]{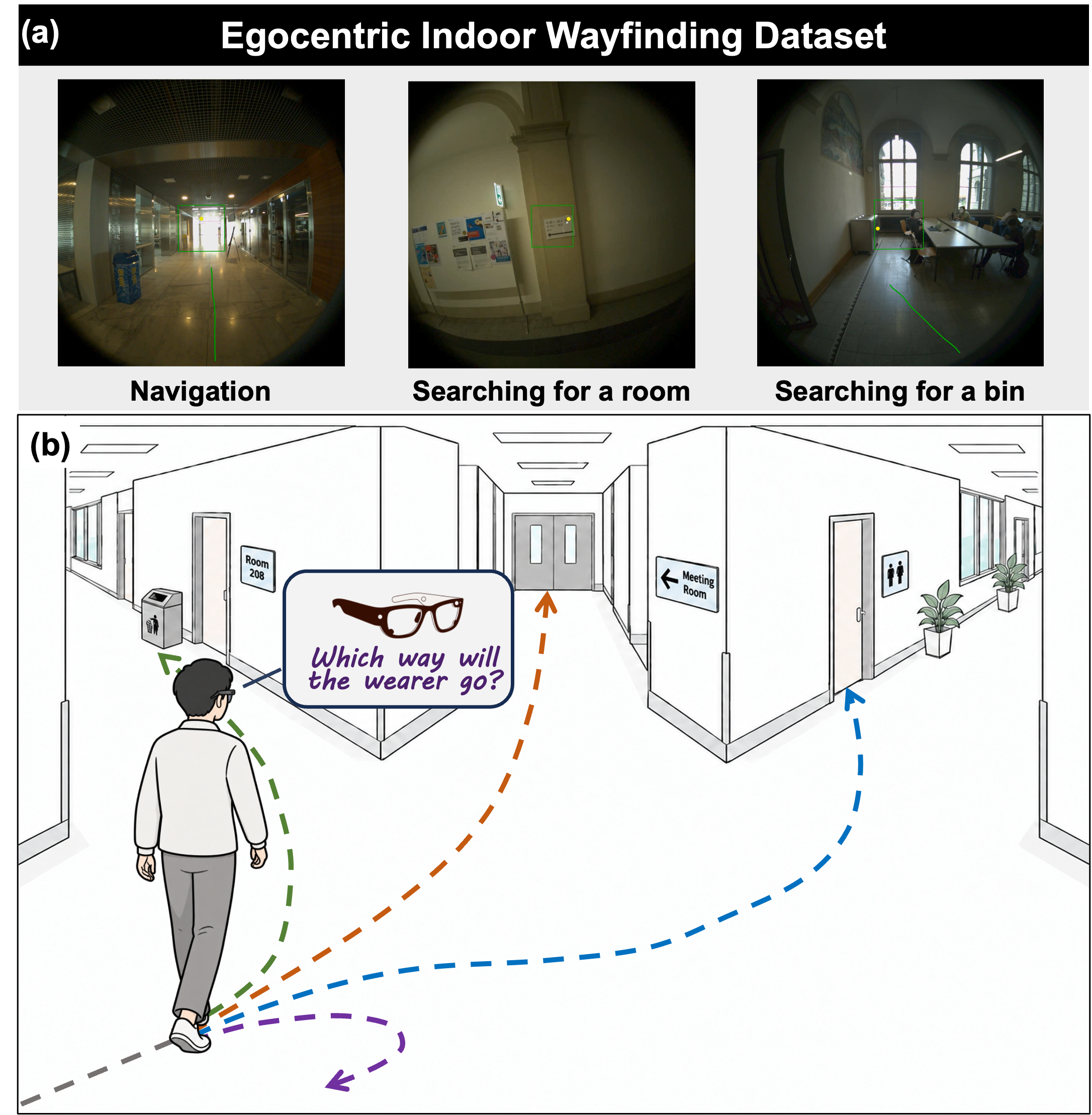}
    \caption{\textbf{Egocentric forecasting for wayfinding.}
    (a) The Egocentric Indoor Wayfinding (EIW) Dataset comprises 16.5 hours of multimodal recordings across 12 wayfinding task types, spanning familiar-route navigation and self-directed room and object search.
    (b) At a given location, there are multiple plausible futures. \emph{EgoNavFlow} uses conditional flow matching to model a distribution over future head-pose sequences from egocentric video, gaze, and past head poses.}
    \label{fig:overview}
\end{figure}

\section{Introduction}
\label{sec:intro}

Forecasting human navigation from egocentric observations can inform our understanding of human-environment interaction and support assistive navigation, AR/VR, and human-robot collaboration~\cite{rodin2021predicting, plizzari2024outlook, ohnbar2018personalized}. Recent methods and datasets have advanced short-horizon egocentric head-pose forecasting~\cite{pan2025lookout, qiu2026egocognav, yehia2026egotraj}. However, these methods predict a single future sequence for navigation and are not designed to represent multiple plausible futures, which may lead to implausible compromises between different alternatives~\cite{pan2025lookout, qiu2026egocognav}. Across diverse wayfinding tasks, similar recent observations may precede different patterns of looking and movement depending on task objectives and search strategies~\cite{tong2017control, alinaghi2024wayfinding}. We focus on everyday indoor wayfinding, spanning familiar-route navigation and self-directed searches for rooms, facilities, and objects. We propose \textbf{EgoNavFlow}, a generative model for egocentric head-pose forecasting. Its encoder compresses visual scene features through learned spatial pooling and fuses them with gaze and head-pose dynamics into multimodal context tokens. A conditional flow-matching decoder~\cite{lipman2022flow, tong2023improving} learns a distribution over future head-pose sequences conditioned on those context tokens (Fig.~\ref{fig:overview}).

Wayfinding unfolds continuously, and behavioral patterns may remain informative over long times, beyond tractable observation windows~\cite{alinaghi2024wayfinding, spiers2008dynamic, brunye2018spatial, geisen2021effects}. Existing egocentric navigation forecasters typically adopt a snapshot-based formulation and use only a short window for each prediction~\cite{pan2025lookout, qiu2026egocognav, yehia2026egotraj}. Simply extending the considered time window would greatly increase computational cost~\cite{wu2022memvit}. For streaming prediction, we additionally introduce a recurrent extension that summarizes successive observation windows in a compact state. This state provides additional context for future generation without enlarging the observation window (Fig.~\ref{fig:recurrent_extension}).

Existing egocentric navigation datasets primarily capture unscripted walking or navigation between specified destinations and waypoints, whereas they hardly cover everyday search tasks~\cite{pan2025lookout, qiu2026egocognav, yehia2026egotraj}. Yet forecasting the behavior of a user during search is often more challenging, and also more valuable for navigation assistance \cite{stein2022eye}. E.g., people gather information and move differently when searching for a target at an unknown location than when following a familiar route to a known destination~\cite{wiener2009taxonomy}. We therefore introduce the \textit{Egocentric Indoor Wayfinding (EIW) Dataset}, comprising 16.5 hours of synchronized egocentric RGB video, gaze, and 6-DoF head poses from 44 participants across 8 large buildings. It covers 12 task types ranging from familiar-route navigation to self-directed searches for rooms, facilities, and everyday objects (Fig.~\ref{fig:overview}(a)). 
%
Our contributions are twofold:
\begin{itemize}
    \item We propose \textit{EgoNavFlow}, which combines a Transformer encoder with a conditional flow-matching decoder to model a distribution over future head-pose sequences from multimodal egocentric observations. Experiments on our dataset and EgoTraj show that it outperforms the evaluated baselines. A recurrent extension incorporates cross-window history during streaming prediction, yielding additional gains across the evaluated models.
    \item We introduce the \textit{Egocentric Indoor Wayfinding Dataset}, a testbed for egocentric head-pose forecasting built around 12 real-world wayfinding task types. It comprises 16.5 hours of multimodal recordings spanning familiar-route navigation and self-directed room and object search.
\end{itemize}

\section{Related work}
\label{sec:formatting}

\subsection{Egocentric Human Navigation Forecasting}
Egocentric navigation forecasting predicts the wearer's future motion from first-person observations. \citet{qiu2022egocentric} introduced CXA-Transformer, which fuses motion history, nearby pedestrian trajectories, and scene context through cascaded cross-attention. \citet{pan2025lookout} proposed LookOut, which uses camera poses to unproject DINO patch features into a shared 3D voxel grid, temporally aggregates the feature volumes, and projects them into BEV for convolutional head-pose regression. EgoCogNav~\cite{qiu2026egocognav} fuses visual, gaze, motion, and goal cues to jointly predict motion and perceived uncertainty. Its predicted uncertainty, supervised by participants' self-reports, conditions motion regression. These regression-based methods predict a single future sequence from a short observation window, without explicitly representing multiple plausible futures. EgoNavFlow instead models a conditional distribution over future head-pose sequences.

The Aria Navigation Dataset (AND)~\cite{pan2025lookout} contains 4 hours of unscripted, goal-free walking indoors and outdoors. The 6-hour Cognition-aware Egocentric Navigation (CEN) dataset~\cite{qiu2026egocognav} captures goal-directed navigation along predefined waypoint sequences from fixed starting points to specified destinations. EgoTraj~\cite{yehia2026egotraj} provides a dataset and benchmark comprising 10.7 hours of outdoor navigation, allowing free route choice between predefined landmarks. However, these datasets provide limited coverage of the behavioral variation associated with diverse search tasks. Our EIW dataset broadens this coverage with 12 indoor wayfinding task types ranging from familiar-route navigation to self-directed search for targets at unknown locations.

\subsection{Generative and Streaming Motion Forecasting}
Generative motion forecasting learns conditional distributions over future movement to represent multiple plausible continuations. Early generative trajectory forecasters used GANs and VAEs to generate diverse futures from latent variables~\cite{gupta2018social, ivanovic2019trajectron}. Subsequent diffusion models learn multimodal future distributions through iterative denoising, improving forecasting accuracy~\cite{gu2022stochastic, jiang2023motiondiffuser}. More recently, MoFlow~\cite{fu2025moflow} and TrajFlow~\cite{yan2025trajflow} learn continuous transformations from noise to future trajectories through flow-matching vector-field regression, achieving strong results on pedestrian and driving benchmarks.

In egocentric motion generation, EgoFlow~\cite{saroha2026egoflow} applies flow matching with geometric constraints to generate 6-DoF object trajectories. Generative policies also produce visually conditioned action sequences for robot navigation~\cite{sridhar2024nomad, gode2025flownav}. Notably, EgoNav~\cite{wang2026learning} learns a diffusion-based navigation prior from human egocentric walking data, conditioned on motion history and a $360^\circ$ visual memory, and deploys it zero-shot on a humanoid robot. Our focus is forecasting the wearer's future head-pose distribution across diverse indoor wayfinding tasks using visual observations, gaze, and past head poses.

Streaming motion forecasting in autonomous driving extends evaluation from isolated snapshots to successive forecasts along continuous sequences~\cite{pang2023streaming}. RealMotion~\cite{song2024motion} accumulates scene context and relays past predictions, while SHARP~\cite{prutsch2026sharp} processes short observation windows and updates agent representations across prediction steps. Existing egocentric navigation forecasters, however, typically treat each short observation window as an independent prediction instance~\cite{pan2025lookout, qiu2026egocognav}. Our recurrent extension maintains a compact state across successive windows, incorporating multimodal history into streaming forecasts without extending the observation window.

\section{Method}

\begin{figure*}[t]  
    \centering
    \includegraphics[width=\linewidth]{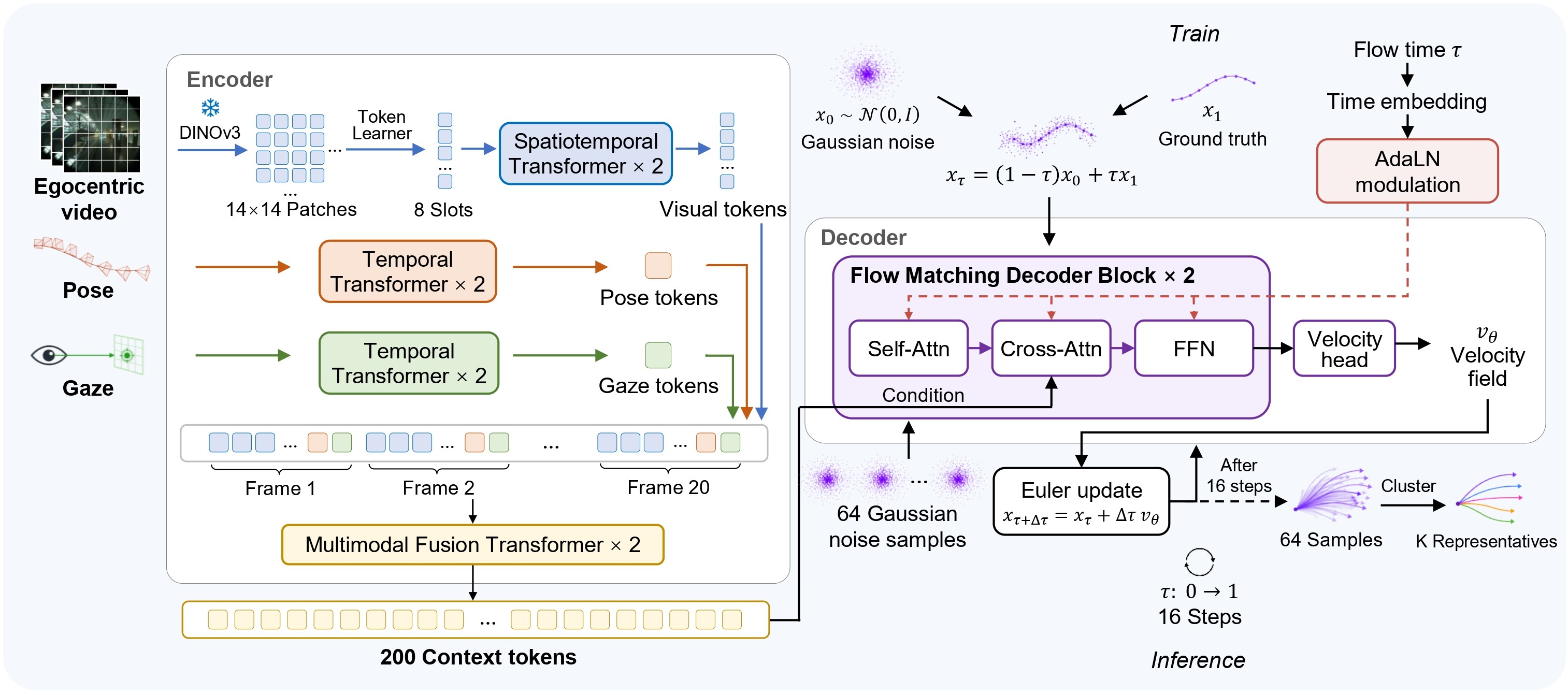}
    \caption{\textbf{Architecture of EgoNavFlow.} EgoNavFlow encodes video, gaze, and past head poses from the current observation window into multimodal context tokens. A conditional flow-matching decoder transforms Gaussian noise into future 6-DoF head-pose sequences, and generated samples are clustered into $K$ representatives.}
    \label{fig:framework}
\end{figure*}

\begin{figure}[t]
    \centering
    \includegraphics[width=\linewidth]{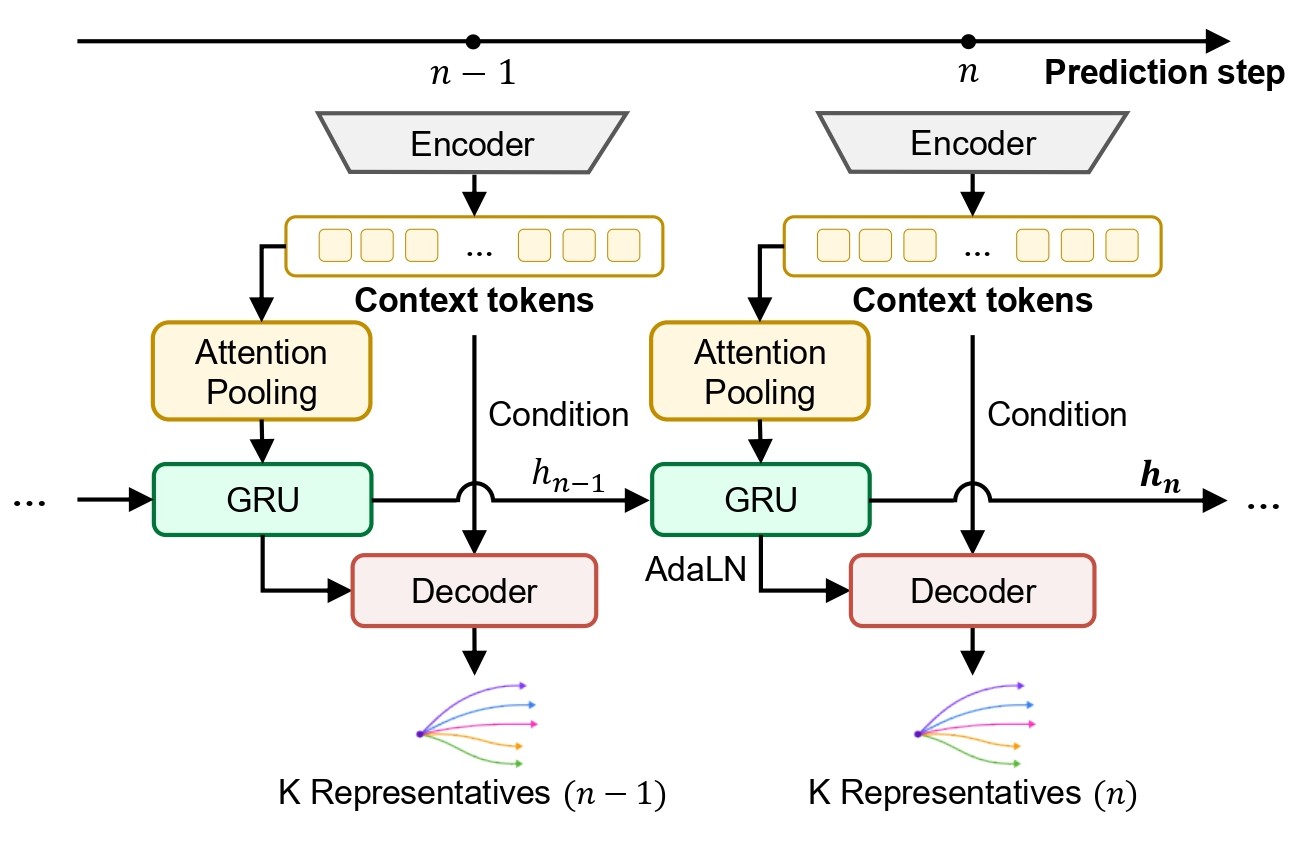}
    \caption{\textbf{Recurrent extension of EgoNavFlow.} Attention-pooled context tokens update a GRU state across successive observation windows. The state provides additional context by conditioning the decoder through AdaLN.}
    \label{fig:recurrent_extension}
\end{figure}

We present EgoNavFlow, a framework for generative egocentric head-pose forecasting (Fig.~\ref{fig:framework}). Its encoder fuses egocentric video, gaze, and past head poses from a short observation window into multimodal context tokens. Conditioned on these tokens, a flow-matching decoder models a distribution over future head-pose sequences. Generated samples are clustered to obtain $K$ representative predictions. We additionally introduce a recurrent extension that incorporates cross-window history during streaming prediction (Sec.~\ref{sec:recurrent_conditioning}).

\subsection{Problem Formulation}

At prediction step $n$, let $t_n$ denote the current frame index. The observation window $\mathcal{O}_n = \{(I_i,\mathbf{g}_i,\mathbf{P}_i)\}_{i=t_n-T_o+1}^{t_n}$ contains $T_o$ frames of synchronized egocentric images, gaze, and head poses. We forecast the next $T_f$ head poses, expressed in the head coordinate frame at $t_n$:
\begin{equation}
    \mathbf{Y}_n =
    [\mathbf{y}_{n,1},\ldots,\mathbf{y}_{n,T_f}]^\top
    \in \mathbb{R}^{T_f\times 9},
\end{equation}
where $\mathbf{y}_{n,j}\in\mathbb{R}^{9}$ represents the head pose at frame $t_n+j$, comprising a 3D translation and a continuous 6D rotation representation~\cite{zhou2019continuity}.

We model the conditional distribution $p_\theta(\mathbf{Y}_n \mid \mathcal{O}_n)$ over future head-pose sequences. At inference, generated samples are clustered to obtain $K$ representative predictions, $\widehat{\mathcal{Y}}_n = \{\widehat{\mathbf{Y}}_n^{(k)}\}_{k=1}^{K}$.

\subsection{Multimodal Observation Encoding}
\label{sec:observation_encoding}

The encoder in Fig.~\ref{fig:framework} maps each observation window $\mathcal{O}_n$ to multimodal context tokens $\mathbf{C}_n$ using modality-specific encoders followed by a fusion Transformer.

\paragraph{Visual encoding.}
We extract patch features from each frame using a frozen DINOv3 backbone~\cite{simeoni2025dinov3}. These features provide spatially detailed scene cues, but processing all patches across time is computationally expensive. We project the features to dimension $d$, add learned 2D spatial embeddings, and apply TokenLearner-style attention pooling~\cite{ryoo2021tokenlearner} to produce $S=8$ visual tokens per frame. Each token is an input-dependent weighted sum of the spatially encoded patch features. After adding temporal positional encodings and learned slot embeddings, a spatiotemporal Transformer jointly processes all $T_oS$ visual tokens.

\paragraph{Head pose and gaze.}
Head-pose features comprise translations and 6D rotation representations in the prediction coordinate frame, together with their time-normalized finite differences. Gaze features comprise normalized image-plane coordinates and displacement rates. Each modality is linearly projected to dimension $d$, augmented with temporal positional encodings, and processed by a separate temporal Transformer, yielding one token per frame.

\paragraph{Multimodal fusion.}
We interleave $S$ visual tokens, one head-pose token, and one gaze token per frame to form $\mathbf{Z}_n$. A fusion Transformer integrates information across modalities and time:
\begin{equation}
    \mathbf{C}_n =
    \operatorname{Transformer}_{\mathrm{fuse}}
    \left(
        \mathbf{Z}_n +
        \mathbf{E}_{\mathrm{time}} +
        \mathbf{E}_{\mathrm{mod}}
    \right),
\end{equation}
where $\mathbf{E}_{\mathrm{time}}$ and $\mathbf{E}_{\mathrm{mod}}$ encode temporal positions and modality identities, respectively. The output $\mathbf{C}_n \in \mathbb{R}^{T_o(S+2)\times d}$ contains 200 context tokens for $T_o=20$ and conditions the flow-matching decoder.

\subsection{Conditional Flow Matching for Head-Pose Forecasting}
\label{sec:flow_matching}
Conditioned on the observation tokens $\mathbf{C}_n$, the decoder in Fig.~\ref{fig:framework} uses conditional flow matching~\cite{lipman2022flow} to model a distribution over future head-pose sequences. We normalize the translation and 6D rotation components using separate scales estimated from the training set, yielding the target $\mathbf{X}_1=\operatorname{Norm}(\mathbf{Y}_n)\in\mathbb{R}^{T_f\times9}$.

\paragraph{Flow-matching objective.}
For each training target, we independently sample Gaussian noise $\mathbf{X}_0\sim\mathcal{N}(\mathbf{0},\mathbf{I})$ and flow time $\tau\sim\mathcal{U}(0,1)$. We construct the interpolated state and target flow velocity:
\begin{equation}
    \mathbf{X}_{\tau}
    =(1-\tau)\mathbf{X}_0+\tau\mathbf{X}_1,
    \qquad
    \mathbf{U}=\mathbf{X}_1-\mathbf{X}_0.
\end{equation}
The conditional vector field $v_{\theta}(\mathbf{X}_{\tau},\tau,\mathbf{C}_n)$ is trained to predict $\mathbf{U}$. Let $\ell_{\mathrm{trans}}$ and $\ell_{\mathrm{rot}}$ denote the MSEs for the translation and rotation components of the flow velocity, each averaged over future frames and its respective feature dimensions. We minimize
\begin{equation}
    \mathcal{L}_{\mathrm{CFM}}
    =
    \mathbb{E}\left[
        \frac{
            \ell_{\mathrm{trans}}
            + \lambda_r \ell_{\mathrm{rot}}
        }{1+\lambda_r}
    \right],
\end{equation}
where the expectation is over training examples, Gaussian noise, and flow time, and $\lambda_r$ controls the relative weighting of the rotation loss.

\paragraph{Conditional decoder.}
We project each 9D vector in $\mathbf{X}_{\tau}$ into a token and add future-step positional encodings. Each decoder block applies self-attention over future tokens, cross-attention to $\mathbf{C}_n$, and a feedforward network. The future tokens serve as cross-attention queries, while $\mathbf{C}_n$ provides keys and values. An embedding of flow time $\tau$ conditions the decoder through adaptive layer normalization (AdaLN) and residual gates~\cite{peebles2023scalable}. A final linear head predicts the vector field in $\mathbb{R}^{T_f\times9}$.

\paragraph{Generation.}
For each forecast, we draw 64 independent Gaussian samples $\widehat{\mathbf{X}}_0\sim\mathcal{N}(\mathbf{0},\mathbf{I})$ and integrate the learned vector field using 16 Euler steps:
\begin{equation}
    \frac{d\widehat{\mathbf{X}}_{\tau}}{d\tau}
    =
    v_{\theta}
    (\widehat{\mathbf{X}}_{\tau},\tau,\mathbf{C}_n),
    \qquad \tau\in[0,1].
\end{equation}

We denormalize the generated sequences and convert their 6D rotations to rotation matrices. We apply $K$-means to complete sequences using scaled translation and rotation-matrix features, with translation and angular scales of $30$\,cm and $20^\circ$, respectively. After inverse scaling, we project the cluster centers' rotation components onto $\mathrm{SO}(3)$ to obtain $K$ representative pose sequences.

\subsection{Cross-Window Recurrent Conditioning}
\label{sec:recurrent_conditioning}
To incorporate history during streaming prediction, we extend EgoNavFlow with a compact recurrent state that summarizes the session observation history $\mathcal{H}_n=(\mathcal{O}_1,\ldots,\mathcal{O}_n)$ (Fig.~\ref{fig:recurrent_extension}).

\paragraph{Recurrent state update.}
At prediction step $n$, we summarize the context tokens $\mathbf{C}_n$ using attention pooling with a learned query shared across windows. The pooled representation updates a GRU~\cite{cho2014learning}:
\begin{equation}
\begin{aligned}
    \mathbf{e}_n
    &= \operatorname{LN}\!\left(
        \operatorname{AttnPool}
        \bigl(\phi(\mathbf{C}_n)\bigr)
    \right), \\
    \mathbf{h}_n
    &= \operatorname{GRU}
       (\mathbf{e}_n,\mathbf{h}_{n-1}),
\end{aligned}
\end{equation}
where $\phi$ projects and normalizes each context token to the state dimension $d_h$, and $\mathbf{e}_n,\mathbf{h}_n\in\mathbb{R}^{d_h}$. We initialize $\mathbf{h}_0=\mathbf{0}$ at each session boundary and update the state with the current window before producing its forecast.

\paragraph{History-conditioned decoding.}
For each decoder block, separate learned projections of $\mathbf{h}_n$ produce scale and shift offsets for cross-attention queries and FFN inputs. These offsets augment the flow-time AdaLN parameters:
\begin{equation}
\begin{aligned}
    \boldsymbol{\gamma}_{\tau,n}
    &= \boldsymbol{\gamma}_{\tau}
       + \Delta\boldsymbol{\gamma}(\mathbf{h}_n), \\
    \boldsymbol{\beta}_{\tau,n}
    &= \boldsymbol{\beta}_{\tau}
       + \Delta\boldsymbol{\beta}(\mathbf{h}_n).
\end{aligned}
\end{equation}
The current context tokens $\mathbf{C}_n$ continue to provide cross-attention keys and values. The resulting vector field $v_{\theta}(\mathbf{X}_{\tau},\tau,\mathbf{C}_n,\mathbf{h}_n)$ conditions generation on both current observations and accumulated context.

The extension uses the same flow-matching objective and is trained on chronologically ordered windows with truncated backpropagation through the current and immediately preceding window. During streaming inference, the state is updated once per prediction step and held fixed across all candidate samples and integration steps.

\paragraph{Extension to other architectures.}
We also apply recurrent conditioning to other forecasting architectures using their own short-window representations. For models with MLP prediction heads, the state modulates hidden features through FiLM~\cite{perez2018film}. Each extension retains the corresponding model's training objective.

\section{Egocentric Indoor Wayfinding Dataset}
\label{sec:dataset}

To study forecasting across diverse everyday wayfinding tasks, we introduce the Egocentric Indoor Wayfinding (EIW) Dataset. It comprises 16.5 hours of synchronized egocentric RGB video, gaze, and 6-DoF head poses across 12 everyday wayfinding task types. Its 802 task sessions comprise 229 familiar-route navigation sessions, 379 room-search sessions, and 194 object-search sessions. Task labels and temporal annotations of observer-rated wayfinding uncertainty are also provided.

\subsection{Data Collection and Tasks}
\label{sec:dataset_collection}

We recruited 44 participants to perform wayfinding tasks across 8 large buildings. All participants were visiting their assigned study buildings for the first time. Participants wore Meta Project Aria glasses~\cite{engel2023project}, while an experimenter assigned a new task after each completion without providing navigational guidance. The study received institutional ethics approval.

Tasks comprise two broad categories: \emph{Navigation} and \emph{Searching} (Fig.~\ref{fig:overview}(a)). In Navigation, participants return to a known destination along the route they have just traveled. In Searching, the target location and route are initially unknown. Searching includes \emph{Room Search}, covering rooms identified by number or name and facilities such as toilets, and \emph{Object Search}, covering objects and amenities such as trash bins and printers. Participants freely choose their search paths and whether and how to use available cues, such as signage and room identifiers for Room Search, and object appearance and scene context for Object Search.

\subsection{Annotations and Processing}
\label{sec:dataset_annotations}

Task labels were assigned according to the instructions given to participants. Observational annotation is established in behavioral research~\cite{altmann1974observational,miles2021machine}. Hesitation and head-scanning can serve as behavioral cues to wayfinding uncertainty~\cite{feng2022development,zhu2022identifying}. Three annotators independently provided continuous ratings of wayfinding uncertainty while watching each video, using a five-point scale (1: uncertain; 5: certain). Their ratings were temporally aligned and averaged. Inter-rater reliability on 2\,s windows was $\mathrm{ICC}(2,3)=0.76$ for the three-rater mean~\cite{koo2016guideline}.

Aria Machine Perception Services (MPS) provided head poses from open-loop visual--inertial odometry and gaze estimates. We aligned these estimates with RGB frames on a nominal 10\,Hz timeline. Faces and license plates were blurred using EgoBlur~\cite{raina2023egoblur}.

\subsection{Dataset Statistics and Comparison}
\label{sec:dataset_statistics}
Detailed task counts and dataset comparisons appear in Supplementary Tables~\ref{tab:task_inventory} and~\ref{tab:dataset_comparison}. Compared with EgoTraj's outdoor navigation recordings~\cite{yehia2026egotraj}, EIW contains fewer nearly straight 6\,s windows (46.4\% versus 62.7\%) and more frequent rapid head rotation (11.6\% versus 2.9\%; Supplementary Table~\ref{tab:behaviour_stats}).

\begin{table*}[t]
\centering
\caption{\textbf{Short-window forecasting on EIW and EgoTraj.} ADE/FDE are in cm and ARE in degrees. For $K>1$, errors are metric-wise best-of-$K$. Bold marks the lowest single-output mean in each column.}
\label{tab:main-result}
\begingroup
\footnotesize
\setlength{\tabcolsep}{3pt}
\renewcommand{\arraystretch}{1.05}
\def\mainscore#1#2{%
    \begin{tabular}[c]{@{}c@{}}
        #1\\[-2pt]
        {\scriptsize\ensuremath{\pm #2}}
    \end{tabular}%
}
\begin{tabular*}{\textwidth}{@{\extracolsep{\fill}}l*{12}{c}@{}}
\toprule
 & \multicolumn{6}{c}{\textbf{Egocentric Indoor Wayfinding}} & \multicolumn{6}{c}{\textbf{EgoTraj}} \\
\cmidrule(lr){2-7}\cmidrule(lr){8-13}
 & \multicolumn{3}{c}{All} & \multicolumn{3}{c}{High Complexity} & \multicolumn{3}{c}{All} & \multicolumn{3}{c}{High Complexity} \\
\cmidrule(lr){2-4}\cmidrule(lr){5-7}\cmidrule(lr){8-10}\cmidrule(lr){11-13}
Method & ADE$\downarrow$ & FDE$\downarrow$ & ARE$\downarrow$ & ADE$\downarrow$ & FDE$\downarrow$ & ARE$\downarrow$ & ADE$\downarrow$ & FDE$\downarrow$ & ARE$\downarrow$ & ADE$\downarrow$ & FDE$\downarrow$ & ARE$\downarrow$ \\
\midrule
Constant Velocity & 115.7 & 270.2 & 75.8 & 200.7 & 491.2 & 80.4 & 98.1 & 203.0 & 54.2 & 287.1 & 615.9 & 62.7 \\
Linear Extrapolation & 121.7 & 274.6 & 51.0 & 209.6 & 494.2 & 61.5 & 89.9 & 174.0 & 24.3 & 205.0 & 410.9 & 29.6 \\
\midrule
CXA~\cite{qiu2022egocentric} & \mainscore{85.1}{0.2} & \mainscore{200.3}{0.7} & \mainscore{34.2}{0.1} & \mainscore{145.3}{0.5} & \mainscore{355.5}{1.0} & \mainscore{49.9}{0.3} & \mainscore{70.4}{0.5} & \mainscore{133.9}{1.5} & \mainscore{13.5}{0.0} & \mainscore{140.6}{0.5} & \mainscore{279.1}{1.7} & \mainscore{20.3}{0.0} \\
EgoCast~\cite{escobar2025egocast} & \mainscore{89.0}{0.1} & \mainscore{209.7}{0.2} & \mainscore{35.3}{0.0} & \mainscore{153.6}{0.2} & \mainscore{378.3}{1.6} & \mainscore{51.9}{0.1} & \mainscore{65.8}{0.3} & \mainscore{124.1}{0.5} & \mainscore{13.7}{0.0} & \mainscore{137.6}{0.2} & \mainscore{276.3}{0.9} & \mainscore{20.7}{0.0} \\
LookOut~\cite{pan2025lookout} & \mainscore{87.8}{0.2} & \mainscore{200.5}{0.4} & \mainscore{34.4}{0.0} & \mainscore{145.7}{0.5} & \mainscore{350.4}{1.2} & \mainscore{50.4}{0.2} & \textemdash & \textemdash & \textemdash & \textemdash & \textemdash & \textemdash \\
EgoCogNav~\cite{qiu2026egocognav} & \mainscore{81.2}{0.2} & \mainscore{197.8}{0.5} & \mainscore{34.9}{0.1} & \mainscore{143.9}{0.8} & \mainscore{362.2}{2.6} & \mainscore{51.7}{0.3} & \mainscore{58.8}{0.0} & \mainscore{115.3}{0.1} & \mainscore{13.6}{0.0} & \mainscore{135.3}{0.5} & \mainscore{277.8}{1.0} & \mainscore{20.7}{0.0} \\
EgoNavFlow ($K=1$) & \mainscore{\textbf{71.4}}{0.3} & \mainscore{\textbf{175.1}}{0.7} & \mainscore{\textbf{32.1}}{0.1} & \mainscore{\textbf{121.2}}{0.1} & \mainscore{\textbf{301.9}}{0.4} & \mainscore{\textbf{44.9}}{0.1} & \mainscore{\textbf{58.0}}{0.4} & \mainscore{\textbf{112.9}}{1.1} & \mainscore{\textbf{12.8}}{0.0} & \mainscore{\textbf{127.6}}{0.5} & \mainscore{\textbf{255.3}}{1.1} & \mainscore{\textbf{19.1}}{0.2} \\
\midrule
EgoNavFlow ($K=3$) & \mainscore{50.2}{0.4} & \mainscore{115.0}{1.0} & \mainscore{24.7}{0.1} & \mainscore{81.9}{0.5} & \mainscore{192.0}{1.6} & \mainscore{31.7}{0.3} & \mainscore{45.0}{0.3} & \mainscore{81.9}{0.4} & \mainscore{10.7}{0.1} & \mainscore{97.5}{0.3} & \mainscore{183.8}{1.3} & \mainscore{15.5}{0.2} \\
EgoNavFlow ($K=5$) & \mainscore{43.9}{0.3} & \mainscore{96.4}{0.8} & \mainscore{22.7}{0.1} & \mainscore{71.1}{0.3} & \mainscore{160.6}{1.3} & \mainscore{28.8}{0.2} & \mainscore{41.4}{0.3} & \mainscore{72.8}{0.5} & \mainscore{10.1}{0.0} & \mainscore{89.6}{0.3} & \mainscore{163.7}{0.5} & \mainscore{14.4}{0.2} \\
\bottomrule
\end{tabular*}
\endgroup
\end{table*}

\section{Experiments}
\label{sec:experiments}

\subsection{Experimental Setup}
\label{sec:experimental_setup}

\paragraph{Evaluation protocol.}
We use EIW as our primary benchmark for diverse everyday wayfinding tasks and additionally evaluate on EgoTraj~\cite{yehia2026egotraj} to assess applicability to navigation. Each dataset is split at the session level into training, validation, and test sets in an approximately 60/20/20 ratio, and learned models are trained and evaluated separately on each dataset. All models use a 2\,s observation window and a 6\,s prediction horizon, with prediction windows sampled at a 1\,s stride across all splits. During evaluation, sessions are processed chronologically. Recurrent extensions carry hidden states across windows and reset them only at session boundaries.

Both datasets contain substantial proportions of nearly straight walking windows (Supplementary Table~\ref{tab:behaviour_stats}). To examine forecasting during changes in direction or speed that may accompany wayfinding decisions, we additionally evaluate a high-complexity subset defined by the Path Complexity Index (PCI)~\cite{akbiyik2023leveraging}, which measures the deviation of the ground-truth future trajectory from constant-velocity extrapolation. We report results on the full test set and the high-complexity subset using the same threshold, $\mathrm{PCI}\geq 2.5$\,m, for both datasets. This subset comprises 25.2\% of test windows in EIW and 16.5\% in EgoTraj.

\paragraph{Metrics.}
We evaluate translation using average and final displacement errors (ADE and FDE), and rotation using average geodesic rotation error (ARE). Although EgoNavFlow is designed to generate multiple plausible futures, we also evaluate a single representative ($K=1$) for comparison with single-output baselines. For $K>1$, we report metric-wise best-of-$K$ errors. Learned-model results are reported as mean $\pm$ standard deviation over three seeds.

\paragraph{Baselines.}
We compare against the non-learning baselines Constant Velocity and Linear Extrapolation, and adapted implementations of CXA~\cite{qiu2022egocentric}, EgoCast~\cite{escobar2025egocast}, LookOut~\cite{pan2025lookout}, and EgoCogNav~\cite{qiu2026egocognav}. LookOut is evaluated only on EIW because the required camera calibration is unavailable for EgoTraj. On EIW, we supervise EgoCogNav's uncertainty prediction using observer ratings in place of participant self-reports. All visual features are extracted using the same frozen DINOv3 backbone~\cite{simeoni2025dinov3}. EgoNav~\cite{wang2026learning} is not evaluated because its code was unavailable at the time of our experiments. To assess the choice of generative formulation, we compare EgoNavFlow with a diffusion variant using the same network architecture in our decoder ablation (Sec.~\ref{sec:ablations}).

\paragraph{Implementation details.}
We use a hidden dimension of $d=512$ and set the rotation loss weight to $\lambda_r=0.5$. The recurrent extension uses a GRU state dimension of $d_h=256$. We train EgoNavFlow for 60 epochs using AdamW, a batch size of 64, and a peak learning rate of $3\times10^{-4}$ with warm-up and cosine decay.

\begin{table}[t]
\centering
\caption{\textbf{Input-modality ablation in EgoNavFlow on EIW} at $K=5$. Bold marks the lowest mean in each column.}
\label{tab:modality_ablation}
\begingroup
\setlength{\tabcolsep}{3pt}
\renewcommand{\arraystretch}{1.0}
\def\modalityscore#1#2{#1\,{\scriptsize\ensuremath{\pm #2}}}
\resizebox{\columnwidth}{!}{%
\begin{tabular}{lcccccc}
\toprule
 & \multicolumn{3}{c}{All} & \multicolumn{3}{c}{High Complexity} \\
\cmidrule(lr){2-4}\cmidrule(lr){5-7}
Variant & ADE$\downarrow$ & FDE$\downarrow$ & ARE$\downarrow$ & ADE$\downarrow$ & FDE$\downarrow$ & ARE$\downarrow$ \\
\midrule
\textbf{Full} & \modalityscore{\textbf{43.9}}{0.3} & \modalityscore{\textbf{96.4}}{0.8} & \modalityscore{\textbf{22.7}}{0.1} & \modalityscore{\textbf{71.1}}{0.3} & \modalityscore{\textbf{160.6}}{1.3} & \modalityscore{\textbf{28.8}}{0.2} \\
w/o Gaze & \modalityscore{44.2}{0.2} & \modalityscore{97.1}{0.3} & \modalityscore{23.0}{0.1} & \modalityscore{72.0}{0.4} & \modalityscore{163.6}{1.2} & \modalityscore{29.2}{0.2} \\
w/o Vision & \modalityscore{53.1}{0.1} & \modalityscore{120.9}{0.3} & \modalityscore{24.1}{0.0} & \modalityscore{86.1}{0.1} & \modalityscore{199.5}{0.4} & \modalityscore{31.5}{0.2} \\
w/o Pose & \modalityscore{60.4}{0.2} & \modalityscore{121.3}{0.5} & \modalityscore{24.1}{0.0} & \modalityscore{85.6}{0.6} & \modalityscore{177.4}{1.6} & \modalityscore{30.6}{0.2} \\
\bottomrule
\end{tabular}%
}
\endgroup
\end{table}

\subsection{Quantitative Results}
Table~\ref{tab:main-result} compares short-window forecasting on EIW and EgoTraj. At $K=1$, EgoNavFlow achieves the lowest single-output mean errors across all reported metrics on both datasets. Relative to the strongest baseline for each metric, EIW full-test ADE, FDE, and ARE decrease by 12.1\%, 11.5\%, and 6.1\%, respectively. These reductions increase to 15.8\%, 13.8\%, and 10.0\% on the high-complexity subset, indicating stronger gains when future motion deviates from constant-velocity extrapolation. Increasing $K$ from 1 to 3 and 5 consistently reduces metric-wise best-of-$K$ errors on both datasets, providing closer matches to the observed futures.

\begin{table}[t]
\centering
\caption{\textbf{Decoder ablation on EIW} at $K=5$. }
\label{tab:decoder_ablation}
\begingroup
\setlength{\tabcolsep}{3pt}
\renewcommand{\arraystretch}{1.0}
\def\decoderscore#1#2{#1\,{\scriptsize\ensuremath{\pm #2}}}
\resizebox{\columnwidth}{!}{%
\begin{tabular}{lcccccc}
\toprule
 & \multicolumn{3}{c}{All} & \multicolumn{3}{c}{High Complexity} \\
\cmidrule(lr){2-4}\cmidrule(lr){5-7}
Decoder & ADE$\downarrow$ & FDE$\downarrow$ & ARE$\downarrow$ & ADE$\downarrow$ & FDE$\downarrow$ & ARE$\downarrow$ \\
\midrule
Diffusion & \decoderscore{46.6}{0.4} & \decoderscore{104.4}{1.1} & \decoderscore{23.2}{0.1} & \decoderscore{72.4}{0.6} & \decoderscore{165.0}{1.7} & \decoderscore{29.7}{0.3} \\
Flow matching & \decoderscore{\textbf{43.9}}{0.3} & \decoderscore{\textbf{96.4}}{0.8} & \decoderscore{\textbf{22.7}}{0.1} & \decoderscore{\textbf{71.1}}{0.3} & \decoderscore{\textbf{160.6}}{1.3} & \decoderscore{\textbf{28.8}}{0.2} \\
\bottomrule
\end{tabular}%
}
\endgroup
\end{table}

\subsection{Ablation Studies}
\label{sec:ablations}

\paragraph{Modality ablation.}
Table~\ref{tab:modality_ablation} evaluates input modalities in EgoNavFlow on EIW at $K=5$. Removing past head poses yields the largest mean errors on the full test set, whereas removing vision is most detrimental across all metrics on the high-complexity subset. These results suggest that visual context is particularly useful for anticipating changes in direction or speed. Removing gaze leads to small increases in all six mean errors, indicating a complementary contribution from gaze.

\paragraph{Decoder ablation.}
We compare flow matching with a diffusion variant using the same network architecture and training schedule on EIW. The diffusion variant is trained to predict Gaussian noise and uses 50 DDIM steps at inference. Both methods generate 64 samples and apply the same $K$-means aggregation to obtain $K=5$ representatives. Flow matching achieves lower mean errors across all six metrics (Table~\ref{tab:decoder_ablation}), supporting its use in EgoNavFlow. At $K=1$, our encoder paired with an EgoCogNav-style regression head yields lower mean errors than EgoCogNav on EIW, while the complete EgoNavFlow further improves all six metrics (Supplementary Sec.~\ref{supp:regression_decoder}). These results support the effectiveness of our multimodal representation and the additional benefit of generative forecasting.

\subsection{Analysis of the Recurrent Extension}
\paragraph{Effect of cross-window history.}

\begin{figure}[htbp]
    \centering
    \includegraphics[width=\linewidth]{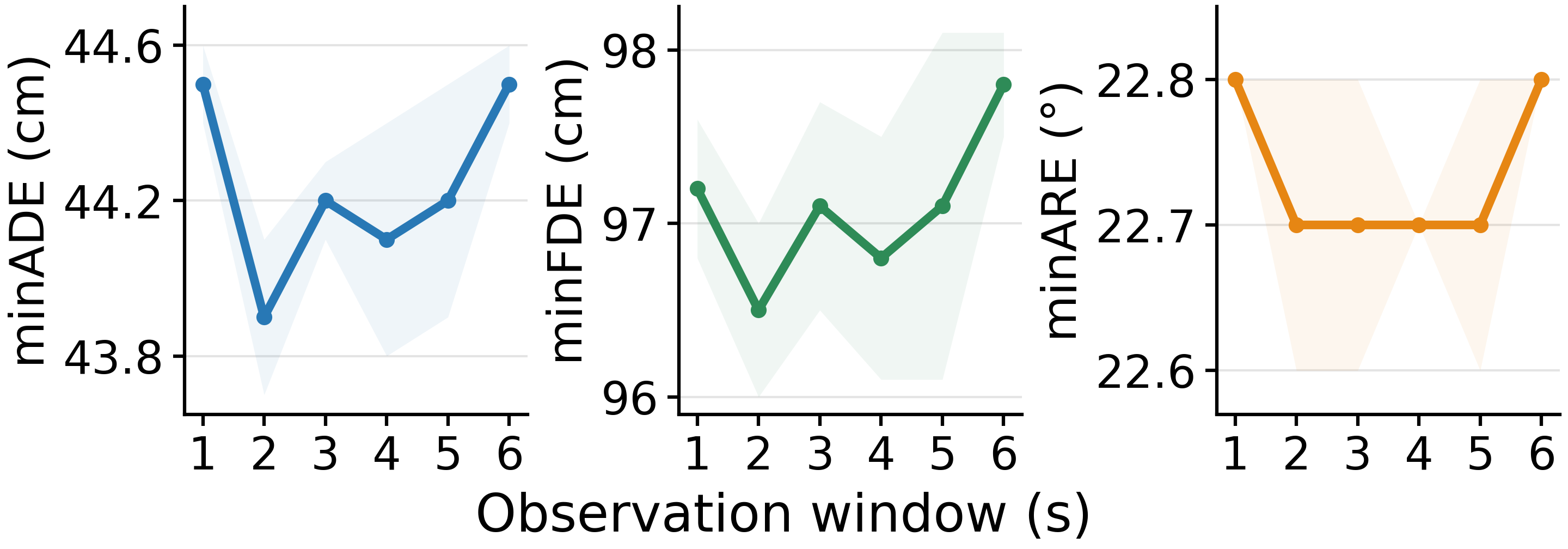}
    \caption{
    \textbf{Effect of observation-window length} in EgoNavFlow on EIW at $K=5$, with a fixed 6\,s prediction horizon.
    }
    \label{fig:observation_window}
\end{figure}

With a fixed 6\,s prediction horizon, extending the observation window beyond 2\,s requires processing more fine-grained tokens at each streaming step, but does not consistently reduce errors (Fig.~\ref{fig:observation_window}). We therefore evaluate a recurrent extension to EgoNavFlow that summarizes successive windows in a compact state, providing additional conditioning alongside fine-grained current-window features in streaming prediction.

Table~\ref{tab:ablation_k3_k5} compares the \emph{Recurrent} extension with two controls and a causal \emph{Transformer} alternative on EIW at $K=5$. \emph{No history} resets the incoming GRU state before each window during both training and inference. \emph{Test-time reset} applies the same operation only at inference using the trained \emph{Recurrent} model. Both retain the current-window state update. \emph{No history} yields errors similar to short-window EgoNavFlow, whereas \emph{Test-time reset} increases all six mean errors relative to \emph{Recurrent}. Using the same pooled window representations and decoder conditioning, the \emph{Transformer} also reduces all six mean errors relative to short-window EgoNavFlow. \emph{Recurrent} achieves the lowest mean errors among the tested variants. Together, these results support the complementary value of cross-window history and our choice of recurrent conditioning in this setting.

Recurrent conditioning provides modest additional gains across the evaluated models. Full comparisons of short-window models and their recurrent extensions on EIW and EgoTraj are provided in Supplementary Secs.~\ref{supp:eiw_results} and~\ref{supp:egotraj}.

\begin{table}[t]
\centering
\caption{\textbf{Recurrent extension and controls in EgoNavFlow on EIW} at $K=5$. Bold marks the lowest mean in each column.}
\label{tab:ablation_k3_k5}
\begingroup
\footnotesize
\setlength{\tabcolsep}{2pt}
\renewcommand{\arraystretch}{1.15}
\resizebox{\columnwidth}{!}{%
\begin{tabular}{@{}l*{6}{c}@{}}
\toprule
 & \multicolumn{3}{c}{All} & \multicolumn{3}{c}{High Complexity} \\
\cmidrule(lr){2-4}\cmidrule(lr){5-7}
Variant & ADE$\downarrow$ & FDE$\downarrow$ & ARE$\downarrow$ & ADE$\downarrow$ & FDE$\downarrow$ & ARE$\downarrow$ \\
\midrule
EgoNavFlow & \recurrentcell{43.9}{0.3} & \recurrentcell{96.4}{0.8} & \recurrentcell{22.7}{0.1} & \recurrentcell{71.1}{0.3} & \recurrentcell{160.6}{1.3} & \recurrentcell{28.8}{0.2} \\
+ Transformer & \recurrentcell{43.5}{0.3} & \recurrentcell{95.6}{0.9} & \recurrentcell{22.7}{0.1} & \recurrentcell{70.0}{0.5} & \recurrentcell{158.2}{1.8} & \recurrentcell{28.6}{0.2} \\
\textbf{+ Recurrent} & \recurrentcell{\textbf{43.4}}{0.2} & \recurrentcell{\textbf{95.4}}{0.4} & \recurrentcell{\textbf{22.6}}{0.1} & \recurrentcell{\textbf{69.5}}{0.3} & \recurrentcell{\textbf{156.8}}{0.5} & \recurrentcell{\textbf{28.4}}{0.3} \\
\midrule
No history & \recurrentcell{43.9}{0.2} & \recurrentcell{96.4}{0.8} & \recurrentcell{22.7}{0.1} & \recurrentcell{70.9}{0.4} & \recurrentcell{160.3}{1.5} & \recurrentcell{28.7}{0.3} \\
Test-time reset & \recurrentcell{45.0}{0.4} & \recurrentcell{98.7}{0.9} & \recurrentcell{23.0}{0.1} & \recurrentcell{73.2}{0.8} & \recurrentcell{164.8}{2.4} & \recurrentcell{29.0}{0.3} \\
\bottomrule
\end{tabular}%
}
\endgroup
\end{table}

\paragraph{Probing the recurrent state.}
To characterize the information captured by the recurrent state, we train linear probes on EIW using frozen GRU states: a classifier for task category (Navigation, Room Search, or Object Search) and a regressor for observer-rated uncertainty. These annotations do not supervise EgoNavFlow. \emph{Recurrent} achieves higher balanced accuracy for task classification and higher Spearman correlation with observer ratings than \emph{No history} and \emph{Test-time reset} (Table~\ref{tab:state_probe}). These results suggest that accumulated history makes task- and behavior-related information more accessible to linear probes. Probe details and additional results are provided in Supplementary Sec.~\ref{supp:probe}.

\begin{table}[t]
\centering
\caption{\textbf{Linear probing of frozen Recurrent states on EIW.}}
\label{tab:state_probe}
\begingroup
\footnotesize
\setlength{\tabcolsep}{5pt}
\renewcommand{\arraystretch}{1.05}
\begin{tabular}{@{}lcc@{}}
\toprule
 & Task category & Uncertainty \\
State & Bal. Acc. (\%) $\uparrow$ & Spearman $\rho$ $\uparrow$ \\
\midrule
No history & \recurrentcell{48.3}{1.1} & \recurrentcell{0.56}{0.02} \\
\textbf{Recurrent} & \recurrentcell{\textbf{56.9}}{1.4} & \recurrentcell{\textbf{0.63}}{0.01} \\
Test-time reset & \recurrentcell{46.3}{1.5} & \recurrentcell{0.53}{0.03} \\
\bottomrule
\end{tabular}
\endgroup
\end{table}

\begin{figure*}[t]  
    \centering
    \includegraphics[width=\linewidth]{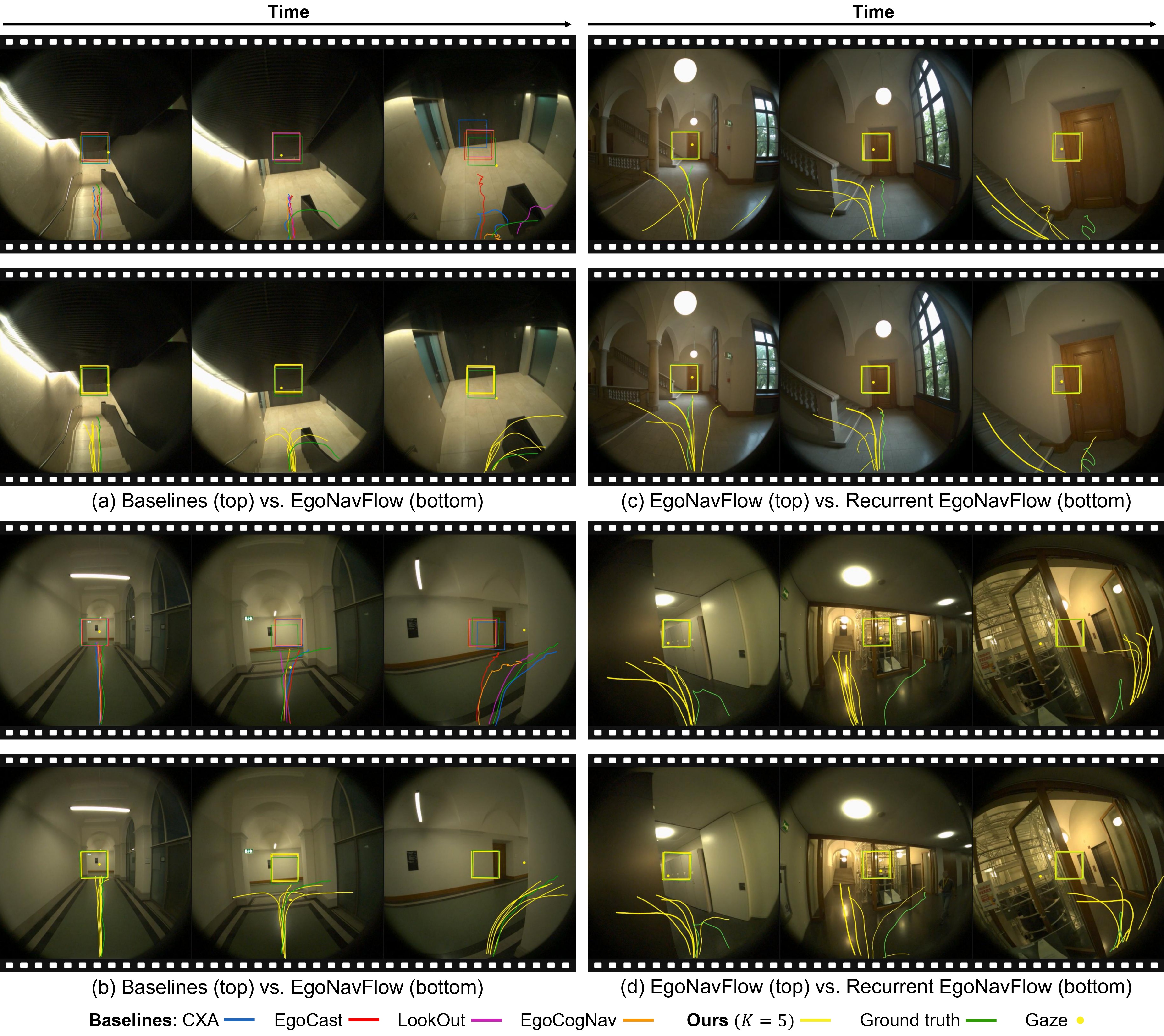}
    \caption{\textbf{Qualitative comparisons.} (a,b) EgoNavFlow versus single-output baselines at a staircase turn and a junction. (c,d) EgoNavFlow versus its recurrent extension during room search. Boxes visualize head orientations, with colors matching the corresponding trajectories.}
    \label{fig:qualitative}
\end{figure*}

\subsection{Qualitative Results}
Fig.~\ref{fig:qualitative} compares predictions from baselines, EgoNavFlow, and its recurrent extension. In the staircase turn and junction examples (a,b), some single-output regression baselines predict intermediate paths or underestimate sharp turns. Such predictions are consistent with a limitation of single-output $L_1$ regression: under multimodal futures, a conditional-median prediction can form an implausible compromise between distinct motion alternatives. EgoNavFlow represents these alternatives with separate candidates, including trajectories closer to the observed future.

Panels (c,d) compare EgoNavFlow with its recurrent extension. During room search near a staircase (c), the recurrent extension includes a room-directed candidate alongside stair-directed alternatives, consistent with the participant's sustained gaze toward room signage and subsequent movement toward the target room. In (d), following repeated changes of direction earlier in the session, the recurrent extension includes a U-turn candidate that better matches the observed continuation.

In these two examples, the short-window and recurrent forecasts remain broadly similar, while recurrent context helps capture alternatives consistent with earlier behavior. This complementary effect aligns with the larger relative gains from recurrent conditioning under best-of-$K$ evaluation, particularly on the high-complexity subset (Supplementary Table~\ref{tab:eiw_full_results}).

\section{Conclusion}
\label{sec:conclusion}
We presented EgoNavFlow for generative head-pose forecasting from multimodal egocentric observations. We also introduced EIW to study forecasting across diverse everyday wayfinding tasks. Experiments on EIW and EgoTraj show that EgoNavFlow outperforms the evaluated baselines, while a recurrent extension provides complementary gains by retaining cross-window history during streaming prediction.

\section*{LLM Usage Statement}
We used ChatGPT and Codex (OpenAI) to assist with coding, figure preparation, writing, and LaTeX formatting. All AI-assisted content was reviewed and verified by the authors. The authors take full responsibility for the final content.

{
    \small
    \bibliographystyle{ieeenat_fullname}
    \bibliography{main}

@String(CVPR= {IEEE Conf. Comput. Vis. Pattern Recog.})

@String(ICCV= {Int. Conf. Comput. Vis.})

@String(AAAI = {AAAI})

@String(VR   = {Vis. Res.})

@String(CVPR  = {CVPR})

@String(ICCV  = {ICCV})

@article{rodin2021predicting,
  title={Predicting the future from first person (egocentric) vision: A survey},
  author={Rodin, Ivan and Furnari, Antonino and Mavroeidis, Dimitrios and Farinella, Giovanni Maria},
  journal={Computer Vision and Image Understanding},
  volume={211},
  pages={103252},
  year={2021},
  publisher={Elsevier}
}

@inproceedings{stein2022eye,
  title={Eye tracking-based {LSTM} for locomotion prediction in {VR}},
  author={Stein, Niklas and Bremer, Gianni and Lappe, Markus},
  booktitle={2022 IEEE Conference on Virtual Reality and 3D User Interfaces (VR)},
  pages={493--503},
  year={2022},
  organization={IEEE}
}

@article{plizzari2024outlook,
  title={An Outlook into the Future of Egocentric Vision},
  author={Plizzari, Chiara and Goletto, Gabriele and Furnari, Antonino and Bansal, Siddhant and Ragusa, Francesco and Farinella, Giovanni Maria and Damen, Dima and Tommasi, Tatiana},
  journal={International Journal of Computer Vision},
  volume={132},
  number={11},
  pages={4880--4936},
  year={2024},
  publisher={Springer}
}

@inproceedings{ohnbar2018personalized,
  title={Personalized dynamics models for adaptive assistive navigation systems},
  author={OhnBar, Eshed and Kitani, Kris and Asakawa, Chieko},
  booktitle={Conference on Robot Learning},
  pages={16--39},
  year={2018},
  organization={PMLR}
}

@inproceedings{pan2025lookout,
  title={{LookOut}: Real-world humanoid egocentric navigation},
  author={Pan, Boxiao and Harley, Adam W and Engelmann, Francis and Liu, C Karen and Guibas, Leonidas J},
  booktitle={2025 IEEE/CVF International Conference on Computer Vision (ICCV)},
  pages={24977--24988},
  year={2025},
  organization={IEEE}
}

@inproceedings{qiu2026egocognav,
  title={{EgoCogNav}: Cognition-aware human egocentric navigation},
  author={Qiu, Zhiwen and Liu, Ziang and Niu, Wenqian and Bhattacharjee, Tapomayukh and Kalantari, Saleh},
  booktitle={European Conference on Computer Vision},
  pages={500--519},
  year={2026},
  organization={Springer}
}

@article{yehia2026egotraj,
  title={{EgoTraj}: Real-World Egocentric Human Trajectory Dataset for Multimodal Prediction},
  author={Yehia, Ahmad and Mohamed, Abduallah and Wang, Tianyi and Byeon, Jiseop and Qian, Kun and Jiao, Junfeng and Claudel, Christian},
  journal={arXiv preprint arXiv:2605.19004},
  year={2026}
}

@article{wiener2009taxonomy,
  title={Taxonomy of human wayfinding tasks: A knowledge-based approach},
  author={Wiener, Jan M and B{\"u}chner, Simon J and H{\"o}lscher, Christoph},
  journal={Spatial Cognition \& Computation},
  volume={9},
  number={2},
  pages={152--165},
  year={2009},
  publisher={Taylor \& Francis}
}

@article{engel2023project,
  title={Project {Aria}: A new tool for egocentric multi-modal {AI} research},
  author={Engel, Jakob and Somasundaram, Kiran and Goesele, Michael and Sun, Albert and Gamino, Alexander and Turner, Andrew and Talattof, Arjang and Yuan, Arnie and Souti, Bilal and Meredith, Brighid and others},
  journal={arXiv preprint arXiv:2308.13561},
  year={2023}
}

@article{raina2023egoblur,
  title={{EgoBlur}: Responsible innovation in {Aria}},
  author={Raina, Nikhil and Somasundaram, Guruprasad and Zheng, Kang and Miglani, Sagar and Saarinen, Steve and Meissner, Jeff and Schwesinger, Mark and Pesqueira, Luis and Prasad, Ishita and Miller, Edward and others},
  journal={arXiv preprint arXiv:2308.13093},
  year={2023}
}

@article{wang2026learning,
  title={Learning Humanoid Navigation From Human Data},
  author={Wang, Weizhuo and Ze, Yanjie and Liu, C Karen and Kennedy, Monroe},
  journal={IEEE Robotics and Automation Letters},
  year={2026},
  publisher={IEEE}
}

@article{tong2017control,
  title={Control of gaze while walking: task structure, reward, and uncertainty},
  author={Tong, Matthew H and Zohar, Oran and Hayhoe, Mary M},
  journal={Journal of Vision},
  volume={17},
  number={1},
  pages={28--28},
  year={2017},
  publisher={The Association for Research in Vision and Ophthalmology}
}

@inproceedings{alinaghi2024wayfinding,
  title={Wayfinding stages: The role of familiarity, gaze events, and visual attention},
  author={Alinaghi, Negar and Giannopoulos, Ioannis},
  booktitle={16th International Conference on Spatial Information Theory (COSIT 2024)},
  pages={1:1--1:21},
  year={2024},
  organization={Schloss Dagstuhl--Leibniz-Zentrum f{\"u}r Informatik}
}

@article{spiers2008dynamic,
  title={The dynamic nature of cognition during wayfinding},
  author={Spiers, Hugo J and Maguire, Eleanor A},
  journal={Journal of Environmental Psychology},
  volume={28},
  number={3},
  pages={232--249},
  year={2008},
  publisher={Elsevier}
}

@article{brunye2018spatial,
  title={Spatial decision dynamics during wayfinding: Intersections prompt the decision-making process},
  author={Bruny{\'e}, Tad T and Gardony, Aaron L and Holmes, Amanda and Taylor, Holly A},
  journal={Cognitive Research: Principles and Implications},
  volume={3},
  number={1},
  pages={13},
  year={2018},
  publisher={Springer}
}

@article{geisen2021effects,
  title={Effects of practice on visuo-spatial attention in a wayfinding task},
  author={Geisen, Mai and Kim, Kyungwan and Klatt, Stefanie and Bock, Otmar},
  journal={Psychological Research},
  volume={85},
  number={8},
  pages={2900--2910},
  year={2021},
  publisher={Springer}
}

@inproceedings{
lipman2022flow,
title={Flow Matching for Generative Modeling},
author={Yaron Lipman and Ricky T. Q. Chen and Heli Ben-Hamu and Maximilian Nickel and Matthew Le},
booktitle={The Eleventh International Conference on Learning Representations },
year={2023},
url={https://openreview.net/forum?id=PqvMRDCJT9t}
}

@article{
tong2023improving,
title={Improving and generalizing flow-based generative models with minibatch optimal transport},
author={Alexander Tong and Kilian Fatras and Nikolay Malkin and Guillaume Huguet and Yanlei Zhang and Jarrid Rector-Brooks and Guy Wolf and Yoshua Bengio},
journal={Transactions on Machine Learning Research},
issn={2835-8856},
year={2024},
url={https://openreview.net/forum?id=CD9Snc73AW}
}

@article{qiu2022egocentric,
  title={Egocentric human trajectory forecasting with a wearable camera and multi-modal fusion},
  author={Qiu, Jianing and Chen, Lipeng and Gu, Xiao and Lo, Frank P-W and Tsai, Ya-Yen and Sun, Jiankai and Liu, Jiaqi and Lo, Benny},
  journal={IEEE Robotics and Automation Letters},
  volume={7},
  number={4},
  pages={8799--8806},
  year={2022},
  publisher={IEEE}
}

@inproceedings{gu2022stochastic,
  title={Stochastic trajectory prediction via motion indeterminacy diffusion},
  author={Gu, Tianpei and Chen, Guangyi and Li, Junlong and Lin, Chunze and Rao, Yongming and Zhou, Jie and Lu, Jiwen},
  booktitle={2022 IEEE/CVF Conference on Computer Vision and Pattern Recognition (CVPR)},
  pages={17092--17101},
  year={2022},
  organization={IEEE}
}

@inproceedings{gupta2018social,
  title={Social {GAN}: Socially acceptable trajectories with generative adversarial networks},
  author={Gupta, Agrim and Johnson, Justin and Fei-Fei, Li and Savarese, Silvio and Alahi, Alexandre},
  booktitle={2018 IEEE/CVF Conference on Computer Vision and Pattern Recognition},
  pages={2255--2264},
  year={2018},
  organization={IEEE}
}

@inproceedings{ivanovic2019trajectron,
  title={The {Trajectron}: Probabilistic multi-agent trajectory modeling with dynamic spatiotemporal graphs},
  author={Ivanovic, Boris and Pavone, Marco},
  booktitle={2019 IEEE/CVF international conference on computer vision (ICCV)},
  pages={2375--2384},
  year={2019},
  organization={IEEE}
}

@inproceedings{jiang2023motiondiffuser,
  title={{MotionDiffuser}: Controllable multi-agent motion prediction using diffusion},
  author={Jiang, Chiyu and Cornman, Andre and Park, Cheolho and Sapp, Benjamin and Zhou, Yin and Anguelov, Dragomir and others},
  booktitle={Proceedings of the IEEE/CVF Conference on Computer Vision and Pattern Recognition (CVPR)},
  pages={9644--9653},
  year={2023}
}

@inproceedings{fu2025moflow,
  title={{MoFlow}: One-step flow matching for human trajectory forecasting via implicit maximum likelihood estimation based distillation},
  author={Fu, Yuxiang and Yan, Qi and Wang, Lele and Li, Ke and Liao, Renjie},
  booktitle={2025 IEEE/CVF Conference on Computer Vision and Pattern Recognition (CVPR)},
  pages={17282--17293},
  year={2025},
  organization={IEEE}
}

@inproceedings{yan2025trajflow,
  title={{TrajFlow}: Multi-modal motion prediction via flow matching},
  author={Yan, Qi and Zhang, Brian and Zhang, Yutong and Yang, Daniel and White, Joshua and Chen, Di and Liu, Jiachao and Liu, Langechuan and Zhuang, Binnan and Shi, Shaoshuai and others},
  booktitle={2025 IEEE/RSJ International Conference on Intelligent Robots and Systems (IROS)},
  pages={3923--3928},
  year={2025},
  organization={IEEE}
}

@inproceedings{sridhar2024nomad,
  title={{NoMaD}: Goal masked diffusion policies for navigation and exploration},
  author={Sridhar, Ajay and Shah, Dhruv and Glossop, Catherine and Levine, Sergey},
  booktitle={2024 IEEE International Conference on Robotics and Automation (ICRA)},
  pages={63--70},
  year={2024},
  organization={IEEE}
}

@inproceedings{gode2025flownav,
  title={{FlowNav}: Combining flow matching and depth priors for efficient navigation},
  author={Gode, Samiran and Nayak, Abhijeet and Oliveira, D{\'e}bora NP and Krawez, Michael and Schmid, Cordelia and Burgard, Wolfram},
  booktitle={2025 IEEE/RSJ International Conference on Intelligent Robots and Systems (IROS)},
  pages={17762--17768},
  year={2025},
  organization={IEEE}
}

@inproceedings{pang2023streaming,
  title={Streaming motion forecasting for autonomous driving},
  author={Pang, Ziqi and Ramanan, Deva and Li, Mengtian and Wang, Yu-Xiong},
  booktitle={2023 IEEE/RSJ International Conference on Intelligent Robots and Systems (IROS)},
  pages={7407--7414},
  year={2023},
  organization={IEEE}
}

@article{song2024motion,
  title={Motion forecasting in continuous driving},
  author={Song, Nan and Zhang, Bozhou and Zhu, Xiatian and Zhang, Li},
  journal={Advances in Neural Information Processing Systems},
  volume={37},
  pages={78147--78168},
  year={2024}
}

@InProceedings{prutsch2026sharp,
    author    = {Prutsch, Alexander and Fruhwirth-Reisinger, Christian and Schinagl, David and Possegger, Horst},
    title     = {{SHARP}: Short-Window Streaming for Accurate and Robust Prediction in Motion Forecasting},
    booktitle = {Proceedings of the IEEE/CVF Conference on Computer Vision and Pattern Recognition (CVPR)},
    month     = {June},
    year      = {2026},
    pages     = {32103-32112}
}

@inproceedings{wu2022memvit,
  title={{MeMViT}: Memory-augmented multiscale vision transformer for efficient long-term video recognition},
  author={Wu, Chao-Yuan and Li, Yanghao and Mangalam, Karttikeya and Fan, Haoqi and Xiong, Bo and Malik, Jitendra and Feichtenhofer, Christoph},
  booktitle={2022 IEEE/CVF Conference on Computer Vision and Pattern Recognition (CVPR)},
  pages={13577--13587},
  year={2022},
  organization={IEEE}
}

@inproceedings{zhou2019continuity,
  title={On the continuity of rotation representations in neural networks},
  author={Zhou, Yi and Barnes, Connelly and Lu, Jingwan and Yang, Jimei and Li, Hao},
  booktitle={2019 IEEE/CVF Conference on Computer Vision and Pattern Recognition (CVPR)},
  pages={5738--5746},
  year={2019},
  organization={IEEE}
}

@article{ryoo2021tokenlearner,
  title={{TokenLearner}: Adaptive space-time tokenization for videos},
  author={Ryoo, Michael and Piergiovanni, AJ and Arnab, Anurag and Dehghani, Mostafa and Angelova, Anelia},
  journal={Advances in Neural Information Processing Systems},
  volume={34},
  pages={12786--12797},
  year={2021}
}

@article{simeoni2025dinov3,
  author={Oriane Siméoni and Huy V. Vo and Maximilian Seitzer and Federico Baldassarre and Maxime Oquab and Cijo Jose and Vasil Khalidov and Marc Szafraniec and Seung Eun Yi and Michaël Ramamonjisoa and Francisco Massa and Daniel Haziza and Luca Wehrstedt and Jianyuan Wang and Timothée Darcet and Théo Moutakanni and Leonel Sentana and Claire Roberts and Andrea Vedaldi and Jamie Tolan and John Brandt and Camille Couprie and Julien Mairal and Hervé Jégou and Patrick Labatut and Piotr Bojanowski},
  title={{DINOv3}},
  year={2026},
  cdate={1767225600000},
  journal={Transactions on Machine Learning Research},
  url={https://openreview.net/forum?id=2NlGyqNjns}
}

@inproceedings{peebles2023scalable,
  title={Scalable diffusion models with transformers},
  author={Peebles, William and Xie, Saining},
  booktitle={2023 IEEE/CVF International Conference on Computer Vision (ICCV)},
  pages={4172--4182},
  year={2023},
  organization={IEEE}
}

@inproceedings{cho2014learning,
  title={Learning phrase representations using {RNN} encoder--decoder for statistical machine translation},
  author={Cho, Kyunghyun and Van Merri{\"e}nboer, Bart and Gul{\c{c}}ehre, {\c{C}}a{\u{g}}lar and Bahdanau, Dzmitry and Bougares, Fethi and Schwenk, Holger and Bengio, Yoshua},
  booktitle={Proceedings of the 2014 Conference on Empirical Methods in Natural Language Processing (EMNLP)},
  pages={1724--1734},
  year={2014}
}

@article{altmann1974observational,
  title={Observational study of behavior: sampling methods},
  author={Altmann, Jeanne},
  journal={Behaviour},
  volume={49},
  number={3-4},
  pages={227--266},
  year={1974},
  publisher={Brill}
}

@article{miles2021machine,
  title={A machine learning approach for detecting vicarious trial and error behaviors},
  author={Miles, Jesse T and Kidder, Kevan S and Wang, Ziheng and Zhu, Yiru and Gire, David H and Mizumori, Sheri JY},
  journal={Frontiers in Neuroscience},
  volume={15},
  pages={676779},
  year={2021},
  publisher={Frontiers Media SA}
}

@article{koo2016guideline,
  title={A guideline of selecting and reporting intraclass correlation coefficients for reliability research},
  author={Koo, Terry K and Li, Mae Y},
  journal={Journal of Chiropractic Medicine},
  volume={15},
  number={2},
  pages={155--163},
  year={2016},
  publisher={National University of Health Sciences}
}

@inproceedings{akbiyik2023leveraging,
 author = {Akbiyik, M. Eren and Savov, Nedko and Paudel, Danda Pani and Popovic, Nikola and Vater, Christian and Hilliges, Otmar and Van Gool, Luc and Wang, Xi},
 booktitle = {International Conference on Learning Representations},
 editor = {Y. Yue and A. Garg and N. Peng and F. Sha and R. Yu},
 pages = {25634--25662},
 title = {Leveraging Driver Field-of-View for Multimodal Ego-Trajectory Prediction},
 url = {https://proceedings.iclr.cc/paper_files/paper/2025/file/40121c4f72e384c6d1d2c1366c39b57e-Paper-Conference.pdf},
 volume = {2025},
 year = {2025}
}

@inproceedings{escobar2025egocast,
  title={{EgoCast}: Forecasting egocentric human pose in the wild},
  author={Escobar, Maria and Puentes, Juanita and Forigua, Cristhian and Pont-Tuset, Jordi and Maninis, Kevis-Kokitsi and Arbelaez, Pablo},
  booktitle={2025 IEEE/CVF Winter Conference on Applications of Computer Vision (WACV)},
  pages={5831--5841},
  year={2025},
  organization={IEEE}
}

@inproceedings{perez2018film,
  title={{FiLM}: Visual reasoning with a general conditioning layer},
  author={Perez, Ethan and Strub, Florian and De Vries, Harm and Dumoulin, Vincent and Courville, Aaron},
  booktitle={Proceedings of the AAAI Conference on Artificial Intelligence},
  volume={32},
  number={1},
  year={2018}
}

@InProceedings{saroha2026egoflow,
    author    = {Saroha, Abhishek and Zeng, Huajian and Zuo, Xingxing and Cremers, Daniel and Wang, Xi},
    title     = {{EgoFlow}: Gradient-Guided Flow Matching for Egocentric {6DoF} Object Motion Generation},
    booktitle = {Proceedings of the IEEE/CVF Conference on Computer Vision and Pattern Recognition (CVPR)},
    month     = {June},
    year      = {2026},
    pages     = {4332-4342}
}

@article{feng2022development,
  title={Development and evaluation of a {VR} research tool to study wayfinding behaviour in a multi-story building},
  author={Feng, Yan and Duives, Dorine C and Hoogendoorn, Serge P},
  journal={Safety Science},
  volume={147},
  pages={105573},
  year={2022},
  publisher={Elsevier}
}

@article{zhu2022identifying,
  title={Identifying uncertainty states during wayfinding in indoor environments: An {EEG} classification study},
  author={Zhu, Bingzhao and Cruz-Garza, Jesus G and Yang, Qi and Shoaran, Mahsa and Kalantari, Saleh},
  journal={Advanced Engineering Informatics},
  volume={54},
  pages={101718},
  year={2022},
  publisher={Elsevier}
}

@inproceedings{sun2023probabilistic,
  title={Probabilistic symmetry for multi-agent dynamics},
  author={Sun, Sophia Huiwen and Walters, Robin and Li, Jinxi and Yu, Rose},
  booktitle={Learning for Dynamics and Control Conference},
  pages={1231--1244},
  year={2023},
  organization={PMLR}
}

@techreport{bishop1994mixture,
  author      = {Bishop, Christopher M.},
  title       = {Mixture Density Networks},
  institution = {Aston University},
  number      = {NCRG/94/004},
  year        = {1994}
}

@article{chai2019multipath,
  title={Multipath: Multiple probabilistic anchor trajectory hypotheses for behavior prediction},
  author={Chai, Yuning and Sapp, Benjamin and Bansal, Mayank and Anguelov, Dragomir},
  journal={arXiv preprint arXiv:1910.05449},
  year={2019}
}

@article{gneiting2007strictly,
  title={Strictly proper scoring rules, prediction, and estimation},
  author={Gneiting, Tilmann and Raftery, Adrian E},
  journal={Journal of the American statistical Association},
  volume={102},
  number={477},
  pages={359--378},
  year={2007},
  publisher={Taylor \& Francis}
}

@inproceedings{shahroudi2024evaluation,
  title={Evaluation of trajectory distribution predictions with energy score},
  author={Shahroudi, Novin and Lepson, Mihkel and Kull, Meelis},
  booktitle={Forty-first International Conference on Machine Learning},
  year={2024}
}

@article{sohn2015learning,
  title={Learning structured output representation using deep conditional generative models},
  author={Sohn, Kihyuk and Lee, Honglak and Yan, Xinchen},
  journal={Advances in neural information processing systems},
  volume={28},
  year={2015}
}

@inproceedings{patel2025uniegomotion,
  title={Uniegomotion: A unified model for egocentric motion reconstruction, forecasting, and generation},
  author={Patel, Chaitanya and Nakamura, Hiroki and Kyuragi, Yuta and Kozuka, Kazuki and Niebles, Juan Carlos and Adeli, Ehsan},
  booktitle={2025 IEEE/CVF International Conference on Computer Vision (ICCV)},
  pages={10318--10329},
  year={2025},
  organization={IEEE}
}
}


\clearpage
\onecolumn


\addtocontents{toc}{\protect\setcounter{tocdepth}{2}}

\begin{center}
    {\Large\bfseries \thetitle\par}
    \vspace{0.5em}
    {\Large Supplementary Material\par}
\end{center}
\vspace{0.5em}

\setcounter{tocdepth}{2}
\tableofcontents

\section{EIW Dataset Details}
\label{supp:dataset}

\paragraph{Task composition.}
Table~\ref{tab:task_inventory} summarizes the distribution of 802 retained task sessions across 12 task types. Each session records one assigned wayfinding task and is labeled according to the task instruction.

\begin{table}[!htbp]
    \centering
    \caption{Task hierarchy and session counts.}
    \label{tab:task_inventory}
    \small
    \setlength{\tabcolsep}{4pt}
    \begin{tabularx}{0.4\linewidth}{@{}Xr@{}}
        \toprule
        Task & Sessions \\
        \midrule
        \textbf{Navigation} & \textbf{229} \\
        \textbf{Searching} & \textbf{573} \\
        \quad\emph{Room Search} & \emph{379} \\
        \qquad Room number & 220 \\
        \qquad Room name & 32 \\
        \qquad Toilet & 125 \\
        \qquad Parking & 1 \\
        \qquad Terrace & 1 \\
        \quad\emph{Object Search} & \emph{194} \\
        \qquad Trash bin & 98 \\
        \qquad Coffee & 28 \\
        \qquad Locker & 6 \\
        \qquad Printer & 26 \\
        \qquad Public sink & 7 \\
        \qquad Table to sit at & 29 \\
        \midrule
        \textbf{Total} & \textbf{802} \\
        \bottomrule
    \end{tabularx}
\end{table}

\paragraph{Comparison with related datasets.}
Table~\ref{tab:dataset_comparison} compares egocentric navigation datasets in duration, modalities, environments, and collection protocols. Our dataset combines familiar-route navigation with self-directed room and object search in indoor environments. For search tasks, participants are given a target but not its location or a prescribed route, and choose their own search paths.

\begin{table*}[!htbp]
    \centering
    \caption{\textbf{Comparison of egocentric navigation datasets and
    collection protocols.}}
    \label{tab:dataset_comparison}
    \small
    \setlength{\tabcolsep}{4pt}
    \renewcommand{\arraystretch}{1.1}
    \begin{tabularx}{\textwidth}{@{}
        >{\raggedright\arraybackslash}p{0.19\textwidth}
        >{\raggedright\arraybackslash}p{0.15\textwidth}
        >{\raggedright\arraybackslash}p{0.12\textwidth}
        r
        >{\raggedright\arraybackslash}X@{}}
        \toprule
        Dataset & Modalities & Environment & Hours
        & Task / protocol \\
        \midrule

        AND (LookOut)~\cite{pan2025lookout}
        & RGB, Pose
        & Indoor \& outdoor
        & 4.0
        & Unscripted walking and navigation \\

        CEN (EgoCogNav)~\cite{qiu2026egocognav}
        & RGB, Pose, Gaze
        & Indoor \& outdoor
        & 6.0
        & Goal-directed navigation through fixed waypoint sequences \\

        EgoTraj~\cite{yehia2026egotraj}
        & RGB, Pose, Gaze
        & Outdoor
        & 10.7
        & Free route choice between predefined landmarks \\

        EgoNav~\cite{wang2026learning}
        & RGB-D, Pose
        & Indoor \& outdoor
        & 5.0
        & General human walking demonstrations for goal-free navigation \\

        \textbf{EIW (ours)}
        & RGB, Pose, Gaze
        & Indoor
        & \textbf{16.5}
        & Task-driven wayfinding across 12 task types,
          including self-directed search \\

        \bottomrule
    \end{tabularx}
\end{table*}

\paragraph{Behavioral comparison with EgoTraj.}
CEN was unavailable to us at the time of analysis \cite{qiu2026egocognav}. To characterize behavioral differences beyond collection protocols, we compare pose-derived locomotion and head-orientation statistics between our dataset and EgoTraj~\cite{yehia2026egotraj} (Table~\ref{tab:behaviour_stats}). Speed and turning statistics use 6\,s windows with a 1\,s stride, matching our prediction horizon. We report median window-averaged speed, computed as path length divided by 6\,s. Turning statistics use the angle between start and endpoint directions. Short pauses are continuous periods of 1--5\,s with speed below 0.5\,m/s.  Head--travel deviation is the percentage of time in which the wearer navigates with their head facing more than $30^\circ$ away from the navigating direction. Rapid head rotation is the percentage of frames with absolute yaw rate above $60^\circ$/s.

Our dataset contains fewer nearly straight windows than EgoTraj (46.4\% versus 62.7\%), more turning and sharp-turn behavior, and higher proportions of head--travel deviation and rapid head rotation. Lower median speed and more time in short pauses further characterize these differences, consistent with movement adjustments and visual exploration during self-directed search.

\begin{table}[!htbp]
    \centering
    \caption{Pose-derived behavioral statistics for our dataset and EgoTraj.}
    \label{tab:behaviour_stats}

    \small
    \setlength{\tabcolsep}{5pt}
    \renewcommand{\arraystretch}{1.12}

    \begin{tabularx}{0.6\linewidth}{@{}>{\raggedright\arraybackslash}Xrr@{}}
        \toprule
        Statistic & EIW (ours) & EgoTraj \\
        \midrule

        \multicolumn{3}{@{}l}{\textit{Locomotion}} \\
        \addlinespace[2pt]
        Median speed (m/s)
            & 1.0 & 1.3 \\
        Short-pause time (\%)
            & 3.9 & 0.8 \\
        Median turn angle ($^\circ$)
            & 22.3 & 11.6 \\
        Nearly straight windows ($<20^\circ$) (\%)
            & 46.4 & 62.7 \\
        Turning windows ($\geq45^\circ$) (\%)
            & 33.6 & 17.3 \\
        Sharp-turn windows ($\geq90^\circ$) (\%)
            & 14.5 & 8.4 \\

        \addlinespace[5pt]
        \multicolumn{3}{@{}l}{\textit{Head orientation}} \\
        \addlinespace[2pt]
        Head--travel deviation ($>30^\circ$) (\%)
            & 25.1 & 20.3 \\
        Rapid head rotation ($>60^\circ$/s) (\%)
            & 11.6 & 2.9 \\

        \bottomrule
    \end{tabularx}
\end{table}

\section{Additional Experimental Results}

\subsection{Evaluation on EIW}
\label{supp:eiw_results}
Table~\ref{tab:eiw_full_results} reports complete results on our dataset (EIW) for short-window models and their recurrent extensions. Recurrent conditioning yields modest reductions in mean error across the evaluated models, complementing the short-window results reported in the main paper.

\begin{table*}[t]
\centering
\caption{\textbf{Full forecasting results on EIW.} ADE/FDE are in cm and ARE in degrees. Learned models report mean $\pm$ standard deviation over three seeds. For $K>1$, errors are metric-wise best-of-$K$. Bold marks the lowest single-output mean in each column.}
\label{tab:eiw_full_results}
\begingroup
\footnotesize
\setlength{\tabcolsep}{2pt}
\renewcommand{\arraystretch}{1.15}
\newcommand{\eiwscore}[2]{#1\,{\scriptsize\ensuremath{\pm #2}}}
\resizebox{\textwidth}{!}{%
\begin{tabular}{@{}l*{12}{c}@{}}
\toprule
 & \multicolumn{6}{c}{\textbf{Short-window}} & \multicolumn{6}{c}{\textbf{+ Recurrent}} \\
\cmidrule(lr){2-7}\cmidrule(lr){8-13}
 & \multicolumn{3}{c}{All} & \multicolumn{3}{c}{High Complexity} & \multicolumn{3}{c}{All} & \multicolumn{3}{c}{High Complexity} \\
\cmidrule(lr){2-4}\cmidrule(lr){5-7}\cmidrule(lr){8-10}\cmidrule(lr){11-13}
Method & ADE$\downarrow$ & FDE$\downarrow$ & ARE$\downarrow$ & ADE$\downarrow$ & FDE$\downarrow$ & ARE$\downarrow$ & ADE$\downarrow$ & FDE$\downarrow$ & ARE$\downarrow$ & ADE$\downarrow$ & FDE$\downarrow$ & ARE$\downarrow$ \\
\midrule
Constant Velocity & 115.7 & 270.2 & 75.8 & 200.7 & 491.2 & 80.4 & \textemdash & \textemdash & \textemdash & \textemdash & \textemdash & \textemdash \\
Linear Extrapolation & 121.7 & 274.6 & 51.0 & 209.6 & 494.2 & 61.5 & \textemdash & \textemdash & \textemdash & \textemdash & \textemdash & \textemdash \\
\midrule
CXA~\cite{qiu2022egocentric} & \eiwscore{85.1}{0.2} & \eiwscore{200.3}{0.7} & \eiwscore{34.2}{0.1} & \eiwscore{145.3}{0.5} & \eiwscore{355.5}{1.0} & \eiwscore{49.9}{0.3} & \eiwscore{84.2}{0.2} & \eiwscore{198.6}{0.3} & \eiwscore{33.9}{0.1} & \eiwscore{143.0}{0.1} & \eiwscore{351.2}{0.6} & \eiwscore{49.1}{0.2} \\
EgoCast~\cite{escobar2025egocast} & \eiwscore{89.0}{0.1} & \eiwscore{209.7}{0.2} & \eiwscore{35.3}{0.0} & \eiwscore{153.6}{0.2} & \eiwscore{378.3}{1.6} & \eiwscore{51.9}{0.1} & \eiwscore{87.8}{0.3} & \eiwscore{205.8}{0.7} & \eiwscore{34.9}{0.1} & \eiwscore{146.2}{0.8} & \eiwscore{356.6}{1.7} & \eiwscore{50.4}{0.3} \\
LookOut~\cite{pan2025lookout} & \eiwscore{87.8}{0.2} & \eiwscore{200.5}{0.4} & \eiwscore{34.4}{0.0} & \eiwscore{145.7}{0.5} & \eiwscore{350.4}{1.2} & \eiwscore{50.4}{0.2} & \eiwscore{87.1}{0.1} & \eiwscore{198.9}{0.4} & \eiwscore{34.2}{0.0} & \eiwscore{144.3}{0.1} & \eiwscore{347.0}{1.0} & \eiwscore{49.9}{0.2} \\
EgoCogNav~\cite{qiu2026egocognav} & \eiwscore{81.2}{0.2} & \eiwscore{197.8}{0.5} & \eiwscore{34.9}{0.1} & \eiwscore{143.9}{0.8} & \eiwscore{362.2}{2.6} & \eiwscore{51.7}{0.3} & \eiwscore{79.5}{0.2} & \eiwscore{193.5}{0.6} & \eiwscore{34.1}{0.1} & \eiwscore{139.2}{0.6} & \eiwscore{348.1}{1.7} & \eiwscore{49.8}{0.2} \\
EgoNavFlow ($K=1$) & \eiwscore{\textbf{71.4}}{0.3} & \eiwscore{\textbf{175.1}}{0.7} & \eiwscore{\textbf{32.1}}{0.1} & \eiwscore{\textbf{121.2}}{0.1} & \eiwscore{\textbf{301.9}}{0.4} & \eiwscore{\textbf{44.9}}{0.1} & \eiwscore{\textbf{71.2}}{0.2} & \eiwscore{\textbf{174.3}}{0.6} & \eiwscore{\textbf{32.0}}{0.1} & \eiwscore{\textbf{120.8}}{0.3} & \eiwscore{\textbf{300.6}}{0.6} & \eiwscore{\textbf{44.8}}{0.1} \\
\midrule
EgoNavFlow ($K=3$) & \eiwscore{50.2}{0.4} & \eiwscore{115.0}{1.0} & \eiwscore{24.7}{0.1} & \eiwscore{81.9}{0.5} & \eiwscore{192.0}{1.6} & \eiwscore{31.7}{0.3} & \eiwscore{49.7}{0.3} & \eiwscore{113.5}{0.9} & \eiwscore{24.5}{0.1} & \eiwscore{80.5}{0.6} & \eiwscore{188.0}{1.6} & \eiwscore{31.5}{0.1} \\
EgoNavFlow ($K=5$) & \eiwscore{43.9}{0.3} & \eiwscore{96.4}{0.8} & \eiwscore{22.7}{0.1} & \eiwscore{71.1}{0.3} & \eiwscore{160.6}{1.3} & \eiwscore{28.8}{0.2} & \eiwscore{43.4}{0.2} & \eiwscore{95.4}{0.4} & \eiwscore{22.6}{0.1} & \eiwscore{69.5}{0.3} & \eiwscore{156.8}{0.5} & \eiwscore{28.4}{0.3} \\
\bottomrule
\end{tabular}%
}
\endgroup
\end{table*}

\subsection{Evaluation on EgoTraj Dataset}
\label{supp:egotraj}

To assess applicability beyond indoor wayfinding, we train and evaluate the models on the outdoor EgoTraj dataset~\cite{yehia2026egotraj}, using an approximately 60/20/20 session-level train/validation/test split. As on EIW, models use 2\,s of observations to forecast 6\,s of future head poses, with prediction windows sampled at a 1\,s stride. The high-complexity subset uses the same threshold, $\mathrm{PCI}\geq 2.5$\,m, and comprises 16.5\% of test windows. LookOut is omitted because the camera calibration required for its 3D feature unprojection is unavailable in the released EgoTraj data. EgoCogNav is trained without auxiliary uncertainty supervision because EgoTraj provides no uncertainty annotations.

Table~\ref{tab:egotraj-result} shows that, at $K=1$, EgoNavFlow achieves the lowest single-output mean errors across all reported metrics in both short-window and recurrent settings. Increasing $K$ further reduces its metric-wise best-of-$K$ errors. Recurrent conditioning provides additional gains across the evaluated models. These results support the applicability of EgoNavFlow and its recurrent extension beyond indoor wayfinding.

Across the models evaluated on both datasets, full-test errors are consistently higher on EIW. For example, short-window EgoNavFlow at $K=1$ yields an ADE of 71.4\,cm on EIW versus 58.0\,cm on EgoTraj, and an ARE of 32.1$^\circ$ versus 12.8$^\circ$. These differences are consistent with the lower proportion of nearly straight walking and more frequent rapid head rotation in EIW (Table~\ref{tab:behaviour_stats}). Together, these findings highlight the greater overall forecasting difficulty of EIW for the evaluated models and its value as a testbed for diverse indoor wayfinding behaviors.

\begin{table*}[t]
\centering
\caption{\textbf{Full forecasting results on EgoTraj.} ADE/FDE are in cm and ARE in degrees. Learned models report mean $\pm$ standard deviation over three seeds. For $K>1$, errors are metric-wise best-of-$K$. Bold marks the lowest single-output mean in each column.}
\label{tab:egotraj-result}
\begingroup
\footnotesize
\setlength{\tabcolsep}{2pt}
\renewcommand{\arraystretch}{1.15}
\def\egoscore#1#2{#1\,{\scriptsize\ensuremath{\pm #2}}}
\resizebox{\textwidth}{!}{%
\begin{tabular}{@{}l*{12}{c}@{}}
\toprule
 & \multicolumn{6}{c}{\textbf{Short-window}} & \multicolumn{6}{c}{\textbf{+ Recurrent}} \\
\cmidrule(lr){2-7}\cmidrule(lr){8-13}
 & \multicolumn{3}{c}{All} & \multicolumn{3}{c}{High Complexity} & \multicolumn{3}{c}{All} & \multicolumn{3}{c}{High Complexity} \\
\cmidrule(lr){2-4}\cmidrule(lr){5-7}\cmidrule(lr){8-10}\cmidrule(lr){11-13}
Method & ADE$\downarrow$ & FDE$\downarrow$ & ARE$\downarrow$ & ADE$\downarrow$ & FDE$\downarrow$ & ARE$\downarrow$ & ADE$\downarrow$ & FDE$\downarrow$ & ARE$\downarrow$ & ADE$\downarrow$ & FDE$\downarrow$ & ARE$\downarrow$ \\
\midrule
Constant Velocity & 98.1 & 203.0 & 54.2 & 287.1 & 615.9 & 62.7 & \textemdash & \textemdash & \textemdash & \textemdash & \textemdash & \textemdash \\
Linear Extrapolation & 89.9 & 174.0 & 24.3 & 205.0 & 410.9 & 29.6 & \textemdash & \textemdash & \textemdash & \textemdash & \textemdash & \textemdash \\
\midrule
CXA~\cite{qiu2022egocentric} & \egoscore{70.4}{0.5} & \egoscore{133.9}{1.5} & \egoscore{13.5}{0.0} & \egoscore{140.6}{0.5} & \egoscore{279.1}{1.7} & \egoscore{20.3}{0.0} & \egoscore{67.0}{0.5} & \egoscore{126.8}{1.1} & \egoscore{13.4}{0.0} & \egoscore{135.9}{0.5} & \egoscore{269.1}{1.7} & \egoscore{20.3}{0.1} \\
EgoCast~\cite{escobar2025egocast} & \egoscore{65.8}{0.3} & \egoscore{124.1}{0.5} & \egoscore{13.7}{0.0} & \egoscore{137.6}{0.2} & \egoscore{276.3}{0.9} & \egoscore{20.7}{0.0} & \egoscore{65.0}{0.4} & \egoscore{124.0}{0.9} & \egoscore{13.6}{0.0} & \egoscore{134.7}{0.6} & \egoscore{268.6}{1.6} & \egoscore{20.6}{0.1} \\
EgoCogNav~\cite{qiu2026egocognav} & \egoscore{58.8}{0.0} & \egoscore{115.3}{0.1} & \egoscore{13.6}{0.0} & \egoscore{135.3}{0.5} & \egoscore{277.8}{1.0} & \egoscore{20.7}{0.0} & \egoscore{58.3}{0.1} & \egoscore{113.9}{0.2} & \egoscore{13.5}{0.0} & \egoscore{132.4}{0.3} & \egoscore{271.0}{0.8} & \egoscore{20.7}{0.1} \\
EgoNavFlow ($K=1$) & \egoscore{\textbf{58.0}}{0.4} & \egoscore{\textbf{112.9}}{1.1} & \egoscore{\textbf{12.8}}{0.0} & \egoscore{\textbf{127.6}}{0.5} & \egoscore{\textbf{255.3}}{1.1} & \egoscore{\textbf{19.1}}{0.2} & \egoscore{\textbf{57.3}}{0.5} & \egoscore{\textbf{111.3}}{1.2} & \egoscore{\textbf{12.8}}{0.0} & \egoscore{\textbf{126.8}}{0.9} & \egoscore{\textbf{253.0}}{1.9} & \egoscore{\textbf{19.1}}{0.1} \\
\midrule
EgoNavFlow ($K=3$) & \egoscore{45.0}{0.3} & \egoscore{81.9}{0.4} & \egoscore{10.7}{0.1} & \egoscore{97.5}{0.3} & \egoscore{183.8}{1.3} & \egoscore{15.5}{0.2} & \egoscore{44.2}{0.6} & \egoscore{79.2}{1.2} & \egoscore{10.6}{0.0} & \egoscore{95.9}{1.3} & \egoscore{177.1}{4.1} & \egoscore{15.3}{0.1} \\
EgoNavFlow ($K=5$) & \egoscore{41.4}{0.3} & \egoscore{72.8}{0.5} & \egoscore{10.1}{0.0} & \egoscore{89.6}{0.3} & \egoscore{163.7}{0.5} & \egoscore{14.4}{0.2} & \egoscore{40.9}{0.4} & \egoscore{70.3}{1.0} & \egoscore{10.0}{0.0} & \egoscore{88.4}{1.4} & \egoscore{157.8}{3.6} & \egoscore{14.2}{0.1} \\
\bottomrule
\end{tabular}%
}
\endgroup
\end{table*}

\subsection{Comparison of Decoders and Generative Formulations}
\label{supp:regression_decoder}

We extend the decoder analysis in Sec.~5.3 of the main paper with single-output and multi-hypothesis comparisons. Although EgoNavFlow is designed to represent multiple plausible futures, single-output comparisons help assess its gains over direct regression baselines. For the decoder comparisons, we retain EgoNavFlow's encoder architecture. To complement these comparisons with an existing generative model, we additionally adapt UniEgoMotion~\cite{patel2025uniegomotion} from 3D full-body motion forecasting to our head-pose forecasting setting, retaining its own conditioning architecture.

\paragraph{Single-output forecasting.} To examine EgoNavFlow's gains beyond its encoder architecture, we replace the flow-matching decoder with two deterministic alternatives: an EgoCogNav-style MLP regression head, and a two-layer Transformer regression decoder matching the flow decoder's depth, width, and attention configuration. Both variants retain the same multimodal encoder architecture and are trained end-to-end using translation $L_1$ and rotation geodesic losses. Transformer regression improves on the MLP, but EgoNavFlow achieves lower mean errors across all six metrics using its $K=1$ representative from 64 generated samples (Table~\ref{tab:regression_decoder}). These results support the benefit of flow-based forecasting over direct regression in this setting.

\paragraph{Multi-hypothesis forecasting.}
To assess the choice of generative decoder for multi-hypothesis forecasting, we compare flow matching with diffusion, conditional variational autoencoder (CVAE), and mixture density network (MDN) on EIW at $K=5$, retaining EgoNavFlow's encoder architecture. We use the diffusion variant described in Sec. 5.3 of the main paper. Our CVAE variant~\cite{sohn2015learning} uses an observation-conditioned Gaussian prior, a training-only posterior conditioned additionally on future poses, and a Transformer decoder with a 64-dimensional latent. Training combines normalized-pose reconstruction MSE with KL regularization. Our MDN variant~\cite{bishop1994mixture} uses a Transformer to predict a five-component diagonal Gaussian mixture over normalized future pose sequences, trained by sequence-level mixture negative log-likelihood. Gaussian-mixture outputs are also used in trajectory forecasting, including MultiPath~\cite{chai2019multipath}.

Flow matching, diffusion, and CVAE generate 64 samples and apply the same K-means aggregation; CVAE samples from its learned conditional prior. MDN directly outputs its five component means. Table~\ref{tab:generative_decoder} shows that flow matching achieves the lowest errors across all reported metrics among these decoder variants. 

To complement EgoNavFlow's decoder ablations with a comparison against an existing generative model, we adapt UniEgoMotion~\cite{patel2025uniegomotion} from egocentric full-body motion modeling to our head-pose forecasting task. UniEgoMotion provides a unified framework for full-body motion reconstruction, forecasting, and generation. Using its official implementation, we adapt the input and output representations to 6-DoF head poses and use its 12-layer Transformer with width 512. We use the same frozen DINOv3 vision backbone. The model jointly denoises the observed and future pose sequence, using inpainting to constrain the reconstructed past to the observed poses during sampling. Inference uses 50-step DDIM sampling as in our diffusion variant, with the same 64-sample generation and $K$-means aggregation protocol as EgoNavFlow. EgoNavFlow achieves lower mean errors across all six metrics at $K=5$ (Table~\ref{tab:generative_decoder}).

\begin{table}[t]
\centering
\caption{\textbf{Single-output decoder comparison on EIW.} ADE/FDE are in cm and ARE in degrees. Results are mean $\pm$ standard deviation over three seeds. EgoNavFlow uses its $K=1$ representative. Bold marks the lowest mean in each column.}
\label{tab:regression_decoder}
\begingroup
\footnotesize
\setlength{\tabcolsep}{3pt}
\renewcommand{\arraystretch}{1.1}
\newcommand{\regscore}[2]{#1\,{\scriptsize\ensuremath{\pm #2}}}
\resizebox{0.65\textwidth}{!}{%
\begin{tabular}{@{}l*{6}{c}@{}}
\toprule
& \multicolumn{3}{c}{All} & \multicolumn{3}{c}{High Complexity} \\
\cmidrule(lr){2-4}\cmidrule(lr){5-7}
Decoder & ADE$\downarrow$ & FDE$\downarrow$ & ARE$\downarrow$ & ADE$\downarrow$ & FDE$\downarrow$ & ARE$\downarrow$ \\
\midrule
MLP regression & \regscore{75.8}{0.5} & \regscore{183.0}{0.9} & \regscore{33.0}{0.0} & \regscore{129.9}{1.6} & \regscore{322.8}{3.9} & \regscore{47.2}{0.5} \\
Transformer regression & \regscore{74.9}{0.5} & \regscore{181.8}{1.2} & \regscore{32.6}{0.2} & \regscore{128.9}{1.1} & \regscore{319.6}{2.5} & \regscore{46.2}{0.5} \\
Flow matching (ours) & \regscore{\textbf{71.4}}{0.3} & \regscore{\textbf{175.1}}{0.7} & \regscore{\textbf{32.1}}{0.1} & \regscore{\textbf{121.2}}{0.1} & \regscore{\textbf{301.9}}{0.4} & \regscore{\textbf{44.9}}{0.1} \\
\bottomrule
\end{tabular}%
}
\endgroup
\end{table}

\begin{table}[t]
\centering
\caption{\textbf{Multi-hypothesis forecasting on EIW at $K=5$.} Decoder variants share EgoNavFlow's multimodal encoder.  $^\dagger$UniEgoMotion is adapted to head-pose forecasting. Errors are metric-wise best-of-$K$, reported as mean $\pm$ standard deviation over three seeds. }
\label{tab:generative_decoder}
\begingroup
\small
\setlength{\tabcolsep}{5pt}
\renewcommand{\arraystretch}{1.15}
\newcommand{\genscore}[2]{#1\,{\scriptsize\ensuremath{\pm #2}}}
\begin{tabular}{@{}l*{6}{c}@{}}
\toprule
& \multicolumn{3}{c}{All} & \multicolumn{3}{c}{High Complexity} \\
\cmidrule(lr){2-4}\cmidrule(lr){5-7}
Method / variant & ADE$\downarrow$ & FDE$\downarrow$ & ARE$\downarrow$ & ADE$\downarrow$ & FDE$\downarrow$ & ARE$\downarrow$ \\
\midrule
MDN & \genscore{44.9}{0.2} & \genscore{101.6}{0.4} & \genscore{22.8}{0.1} & \genscore{72.5}{0.2} & \genscore{171.4}{0.6} & \genscore{29.1}{0.2} \\
CVAE & \genscore{46.4}{0.3} & \genscore{104.0}{0.7} & \genscore{23.0}{0.1} & \genscore{74.2}{0.1} & \genscore{170.1}{0.5} & \genscore{29.6}{0.1} \\
Diffusion & \genscore{46.6}{0.4} & \genscore{104.4}{1.1} & \genscore{23.2}{0.1} & \genscore{72.4}{0.6} & \genscore{165.0}{1.7} & \genscore{29.7}{0.3} \\
Flow matching (ours) & \genscore{\textbf{43.9}}{0.3} & \genscore{\textbf{96.4}}{0.8} & \genscore{\textbf{22.7}}{0.1} & \genscore{\textbf{71.1}}{0.3} & \genscore{\textbf{160.6}}{1.3} & \genscore{\textbf{28.8}}{0.2} \\
\midrule
UniEgoMotion$^\dagger$~\cite{patel2025uniegomotion} & \genscore{55.0}{1.0} & \genscore{116.7}{2.0} & \genscore{24.5}{0.2} & \genscore{82.9}{1.2} & \genscore{182.9}{2.5} & \genscore{31.7}{0.2} \\
\bottomrule
\end{tabular}
\endgroup
\end{table}

\begin{table}[t]
\centering
\caption{\textbf{Distributional evaluation on EIW.} Energy Score (ES) evaluates short-window predictions; $K$ denotes the number of output hypotheses. Values are mean $\pm$ sample standard deviation over three seeds. Lower is better; bold marks the lowest mean in each column.}
\label{tab:energy_score}
\begingroup
\small
\setlength{\tabcolsep}{3pt}
\renewcommand{\arraystretch}{1.15}
\def\esresult#1#2{\ensuremath{#1}\,{\footnotesize\ensuremath{\pm #2}}}
\begin{tabular}{@{}lccc@{}}
\toprule
Method & $K$ & Energy Score All$\downarrow$ & Energy Score High Complexity$\downarrow$ \\
\midrule
CXA~\cite{qiu2022egocentric} & 1 & \esresult{3.703}{0.007} & \esresult{6.285}{0.017} \\
EgoCast~\cite{escobar2025egocast} & 1 & \esresult{3.870}{0.001} & \esresult{6.654}{0.012} \\
LookOut~\cite{pan2025lookout} & 1 & \esresult{3.774}{0.008} & \esresult{6.258}{0.021} \\
EgoCogNav~\cite{qiu2026egocognav} & 1 & \esresult{3.616}{0.008} & \esresult{6.321}{0.034} \\
EgoNavFlow (regression) & 1 & \esresult{3.371}{0.017} & \esresult{5.699}{0.068} \\
EgoNavFlow & 1 & \esresult{3.215}{0.010} & \esresult{5.340}{0.005} \\
\midrule
MDN & 5 & \esresult{2.555}{0.009} & \esresult{4.323}{0.020} \\
CVAE & 5 & \esresult{2.561}{0.007} & \esresult{4.332}{0.023} \\
Diffusion & 5 & \esresult{2.691}{0.019} & \esresult{4.546}{0.032} \\
UniEgoMotion$^\dagger$~\cite{patel2025uniegomotion} & 5 & \esresult{2.971}{0.033} & \esresult{4.761}{0.022} \\
EgoNavFlow & 5 & \esresult{\mathbf{2.519}}{0.011} & \esresult{\mathbf{4.267}}{0.013} \\
\bottomrule
\end{tabular}
\endgroup
\end{table}

\subsection{Distributional Evaluation}
\label{supp:distributional_evaluation}
Best-of-$K$ errors are widely used in multimodal trajectory forecasting~\cite{gupta2018social}, but assess only the closest candidate to the observed future and do not evaluate the predictive distribution. We additionally report the energy score (ES), a proper scoring rule for multivariate predictive distributions~\cite{gneiting2007strictly,sun2023probabilistic,shahroudi2024evaluation}.

We evaluate the final predictive distributions on EIW. Flow matching, diffusion, and CVAE use $K$ representatives from 64 generated samples, weighted by their cluster proportions. MDN uses its five component means, weighted by the predicted mixture probabilities. Single-output predictions are point masses with unit probability. For a ground-truth sequence $\mathbf{Y}$, we compute
\begin{equation}
\begin{aligned}
\mathrm{ES} ={}& \sum_{k=1}^{K} w_k d(\widehat{\mathbf{Y}}^{(k)},\mathbf{Y}) \\
&- \frac{1}{2}\sum_{k=1}^{K}\sum_{l=1}^{K} w_k w_l d(\widehat{\mathbf{Y}}^{(k)},\widehat{\mathbf{Y}}^{(l)}).
\end{aligned}
\end{equation}
where $w_k$ are nonnegative probabilities summing to one.

Here, $d$ is the Euclidean distance between normalized pose-sequence embeddings. We normalize translation distances by 30\,cm and Euclidean distances between flattened rotation matrices by the distance for a $20^\circ$ rotation. We sum their squares with a rotation weight of $0.5$, average over future frames, and take the square root. All models use the same settings. For a deterministic prediction, the second term vanishes and ES reduces to its distance from the ground truth, allowing single-output and multi-hypothesis forecasts to be evaluated under the same scoring rule. ES accounts for both distances to the observation and distances between predictions, weighted by their probabilities, adding implausible candidates therefore does not necessarily lower the score. Scores are averaged over test windows; lower is better.

Table~\ref{tab:energy_score} shows that EgoNavFlow at $K=5$ achieves the lowest ES across all evaluated models on both subsets, including the diffusion, CVAE, MDN variants, and UniEgoMotion. Relative to its $K=1$ representation, ES decreases from 3.215 to 2.519 on the full test set and from 5.340 to 4.267 on the high-complexity subset. These results support the benefit of representing future head poses with multiple weighted hypotheses, providing distributional evidence beyond best-of-$K$ accuracy. The comparison with alternative decoders further supports flow matching as an effective choice for probabilistic head-pose forecasting.

\subsection{Evaluation on Held-Out Buildings}
\label{supp:building_heldout}

Like EgoTraj~\cite{yehia2026egotraj}, we complement the main session-level evaluation (Sec. 5.1) with an additional generalization test. We use a building-disjoint split to assess forecasting in environments unseen during training.

This evaluation uses EIW recordings from eight buildings, with two buildings for training, two for validation, and four for testing. The splits account for 69.2\%, 11.5\%, and 19.3\% of recording time, respectively. All models are retrained using the same training and evaluation settings as in the main experiments. The high-complexity subset, defined by the same PCI threshold, comprises 28.5\% of test windows.

Table~\ref{tab:building_heldout} reports results over three seeds. All evaluated learned models yield higher mean errors than under the session-level split. Nevertheless, EgoNavFlow at $K=1$ achieves the lowest mean errors across all six metrics. Relative to the strongest baseline for each metric, it reduces full-test ADE, FDE, and ARE by 11.3\%, 10.9\%, and 6.8\%, respectively, and by 14.1\%, 10.4\%, and 8.7\% on the high-complexity subset. Increasing $K$ further reduces best-of-$K$ errors. These results support EgoNavFlow's generalization to unseen buildings, where it retains its advantage over the evaluated baselines.

\begin{table*}[t]
\centering
\caption{\textbf{Short-window forecasting on held-out EIW buildings.} ADE/FDE are in cm and ARE in degrees. Learned models report mean $\pm$ sample standard deviation over three seeds. For $K>1$, errors are metric-wise best-of-$K$. Bold marks the lowest single-output mean in each column.}
\label{tab:building_heldout}
\begingroup
\footnotesize
\setlength{\tabcolsep}{4pt}
\renewcommand{\arraystretch}{1.15}
\newcommand{\heldoutscore}[2]{#1\,{\scriptsize\ensuremath{\pm #2}}}
\begin{tabular}{@{}l*{6}{c}@{}}
\toprule
 & \multicolumn{3}{c}{All} & \multicolumn{3}{c}{High Complexity} \\
\cmidrule(lr){2-4}\cmidrule(lr){5-7}
Method & ADE$\downarrow$ & FDE$\downarrow$ & ARE$\downarrow$ & ADE$\downarrow$ & FDE$\downarrow$ & ARE$\downarrow$ \\
\midrule
Constant Velocity & 121.2 & 285.2 & 79.2 & 200.5 & 492.4 & 82.9 \\
Linear Extrapolation & 129.8 & 294.4 & 54.1 & 213.8 & 503.7 & 65.2 \\
\midrule
CXA~\cite{qiu2022egocentric} & \heldoutscore{95.1}{0.1} & \heldoutscore{225.7}{0.5} & \heldoutscore{38.9}{0.1} & \heldoutscore{155.7}{1.3} & \heldoutscore{380.3}{3.2} & \heldoutscore{56.2}{0.3} \\
EgoCast~\cite{escobar2025egocast} & \heldoutscore{97.0}{0.3} & \heldoutscore{227.8}{1.6} & \heldoutscore{39.5}{0.0} & \heldoutscore{157.0}{0.6} & \heldoutscore{383.7}{0.5} & \heldoutscore{56.5}{0.3} \\
LookOut~\cite{pan2025lookout} & \heldoutscore{95.9}{0.3} & \heldoutscore{220.1}{0.6} & \heldoutscore{38.2}{0.0} & \heldoutscore{150.8}{0.1} & \heldoutscore{358.6}{0.9} & \heldoutscore{54.4}{0.2} \\
EgoCogNav~\cite{qiu2026egocognav} & \heldoutscore{88.6}{0.1} & \heldoutscore{216.7}{0.2} & \heldoutscore{38.8}{0.1} & \heldoutscore{149.9}{0.5} & \heldoutscore{375.9}{1.2} & \heldoutscore{56.7}{0.3} \\
EgoNavFlow ($K=1$) & \heldoutscore{\textbf{78.6}}{0.4} & \heldoutscore{\textbf{193.1}}{0.9} & \heldoutscore{\textbf{35.6}}{0.2} & \heldoutscore{\textbf{128.8}}{1.3} & \heldoutscore{\textbf{321.3}}{3.7} & \heldoutscore{\textbf{49.7}}{0.7} \\
\midrule
EgoNavFlow ($K=3$) & \heldoutscore{55.4}{0.6} & \heldoutscore{128.1}{1.5} & \heldoutscore{27.1}{0.3} & \heldoutscore{86.0}{1.4} & \heldoutscore{203.0}{3.6} & \heldoutscore{34.5}{0.7} \\
EgoNavFlow ($K=5$) & \heldoutscore{48.6}{0.4} & \heldoutscore{108.5}{1.5} & \heldoutscore{24.9}{0.2} & \heldoutscore{74.9}{1.2} & \heldoutscore{171.0}{3.9} & \heldoutscore{31.2}{0.6} \\
\bottomrule
\end{tabular}
\endgroup
\end{table*}

\begin{table*}[t]
\centering
\caption{\textbf{Short-window forecasting on held-out EIW participants.} ADE/FDE are in cm and ARE in degrees. Learned models report mean $\pm$ sample standard deviation over three seeds. For $K>1$, errors are metric-wise best-of-$K$. Bold marks the lowest single-output mean in each column.}
\label{tab:participant_heldout}
\begingroup
\footnotesize
\setlength{\tabcolsep}{4pt}
\renewcommand{\arraystretch}{1.15}
\newcommand{\participantcell}[2]{#1\,{\scriptsize\ensuremath{\pm #2}}}
\begin{tabular}{@{}l*{6}{c}@{}}
\toprule
& \multicolumn{3}{c}{All} & \multicolumn{3}{c}{High Complexity} \\
\cmidrule(lr){2-4}\cmidrule(lr){5-7}
Method & ADE$\downarrow$ & FDE$\downarrow$ & ARE$\downarrow$ & ADE$\downarrow$ & FDE$\downarrow$ & ARE$\downarrow$ \\
\midrule
Constant Velocity & 112.1 & 261.5 & 77.0 & 196.8 & 479.6 & 81.5 \\
Linear Extrapolation & 119.5 & 268.5 & 51.6 & 204.7 & 479.7 & 61.9 \\
\midrule
CXA~\cite{qiu2022egocentric} & \participantcell{85.1}{0.5} & \participantcell{198.9}{0.9} & \participantcell{34.7}{0.1} & \participantcell{141.5}{0.1} & \participantcell{343.2}{0.7} & \participantcell{49.3}{0.2} \\
EgoCast~\cite{escobar2025egocast} & \participantcell{88.3}{0.2} & \participantcell{206.2}{0.4} & \participantcell{35.6}{0.2} & \participantcell{149.5}{0.3} & \participantcell{365.1}{1.1} & \participantcell{51.2}{0.3} \\
LookOut~\cite{pan2025lookout} & \participantcell{87.7}{0.3} & \participantcell{197.8}{0.5} & \participantcell{34.8}{0.1} & \participantcell{142.5}{0.2} & \participantcell{337.6}{1.0} & \participantcell{49.5}{0.2} \\
EgoCogNav~\cite{qiu2026egocognav} & \participantcell{81.5}{0.1} & \participantcell{196.0}{0.4} & \participantcell{35.4}{0.1} & \participantcell{139.9}{0.8} & \participantcell{347.8}{1.9} & \participantcell{50.7}{0.4} \\
EgoNavFlow ($K=1$) & \participantcell{\textbf{72.6}}{0.1} & \participantcell{\textbf{176.0}}{0.3} & \participantcell{\textbf{32.7}}{0.1} & \participantcell{\textbf{121.8}}{0.9} & \participantcell{\textbf{301.2}}{2.2} & \participantcell{\textbf{45.6}}{0.4} \\
\midrule
EgoNavFlow ($K=3$) & \participantcell{51.1}{0.1} & \participantcell{116.2}{0.4} & \participantcell{25.2}{0.1} & \participantcell{81.9}{0.5} & \participantcell{190.4}{1.1} & \participantcell{32.2}{0.1} \\
EgoNavFlow ($K=5$) & \participantcell{44.6}{0.1} & \participantcell{97.2}{0.5} & \participantcell{23.3}{0.0} & \participantcell{71.0}{0.2} & \participantcell{159.6}{0.7} & \participantcell{29.2}{0.1} \\
\bottomrule
\end{tabular}
\endgroup
\end{table*}

\subsection{Evaluation on Held-Out Participants}
\label{supp:participant_heldout}
To assess generalization to unseen participants, we partition the 44 participants into 26/9/9 for training, validation, and testing (approximately 60/20/20), keeping all sessions from each participant in one split. All eight buildings are represented in each split. Training and evaluation settings follow the main experiments.

Table~\ref{tab:participant_heldout} shows that EgoNavFlow achieves the lowest single-output mean errors across all six metrics, with further reductions in best-of-$K$ errors as $K$ increases. Its full-test errors remain close to the session-level results: at $K=1$, ADE is 72.6 versus 71.4\,cm, and ARE is 32.7$^\circ$ versus 32.1$^\circ$. These results support EgoNavFlow's generalization to unseen participants within the evaluated environments. Its errors are also lower than under the building-held-out protocol (Table~\ref{tab:building_heldout}), suggesting that forecasting in unseen buildings presents a greater challenge under the evaluated splits.

\subsection{Task-wise Forecasting on EIW}
\label{supp:task_wise}
In addition to evaluating on the high-complexity subset, we analyze forecasting performance across EIW's three task categories: Navigation, Room Search, and Object Search. Table~\ref{tab:task-breakdown-all} reports short-window results on the full test set under the session-level split, grouped by assigned task category. The same trained models are evaluated across all three categories.

Across the evaluated learned models, both search categories yield higher translation and rotation errors than familiar-route Navigation. The difference is particularly pronounced for rotation: EgoNavFlow at $K=1$ yields an ARE of 25.6$^\circ$ for Navigation, compared with 33.0$^\circ$ for Room Search and 34.5$^\circ$ for Object Search. EgoNavFlow achieves the lowest single-output mean errors across all three metrics in every category, and increasing $K$ further reduces its best-of-$K$ errors. These findings highlight the challenges of head-pose forecasting during self-directed search and the value of EIW for evaluating forecasting across diverse everyday wayfinding tasks.

\begin{table*}[t]
\centering
\caption{\textbf{Task-wise short-window forecasting on EIW.} Results use the original session-level split. ADE/FDE are in cm and ARE in degrees. Learned models report mean $\pm$ standard deviation over three seeds. For $K>1$, errors are metric-wise best-of-$K$. }
\label{tab:task-breakdown-all}
\begingroup
\footnotesize
\setlength{\tabcolsep}{2pt}
\renewcommand{\arraystretch}{1.15}
\newcommand{\taskscore}[2]{#1\,{\scriptsize\ensuremath{\pm #2}}}
\begin{tabular*}{\textwidth}{@{\extracolsep{\fill}}l*{9}{c}@{}}
\toprule
 & \multicolumn{3}{c}{Navigation} & \multicolumn{3}{c}{Room Search} & \multicolumn{3}{c}{Object Search} \\
\cmidrule(lr){2-4}\cmidrule(lr){5-7}\cmidrule(lr){8-10}
Method & ADE$\downarrow$ & FDE$\downarrow$ & ARE$\downarrow$ & ADE$\downarrow$ & FDE$\downarrow$ & ARE$\downarrow$ & ADE$\downarrow$ & FDE$\downarrow$ & ARE$\downarrow$ \\
\midrule
Constant Velocity & 119.5 & 279.2 & 75.5 & 115.0 & 268.8 & 75.8 & 114.8 & 267.0 & 76.1 \\
Linear Extrapolation & 123.3 & 281.5 & 43.0 & 121.3 & 273.6 & 52.2 & 121.5 & 272.3 & 53.9 \\
\midrule
CXA~\cite{qiu2022egocentric} & \taskscore{78.2}{0.3} & \taskscore{185.1}{0.2} & \taskscore{28.3}{0.2} & \taskscore{85.8}{0.2} & \taskscore{202.0}{0.6} & \taskscore{35.1}{0.0} & \taskscore{88.6}{0.6} & \taskscore{207.3}{1.7} & \taskscore{36.5}{0.2} \\
EgoCast~\cite{escobar2025egocast} & \taskscore{83.9}{0.3} & \taskscore{201.1}{0.9} & \taskscore{29.6}{0.1} & \taskscore{89.5}{0.1} & \taskscore{210.7}{0.2} & \taskscore{36.1}{0.1} & \taskscore{91.5}{0.0} & \taskscore{213.3}{0.4} & \taskscore{37.4}{0.1} \\
LookOut~\cite{pan2025lookout} & \taskscore{80.8}{0.2} & \taskscore{187.5}{0.8} & \taskscore{28.2}{0.2} & \taskscore{88.4}{0.2} & \taskscore{202.2}{0.6} & \taskscore{35.3}{0.0} & \taskscore{91.6}{0.3} & \taskscore{205.8}{0.7} & \taskscore{36.6}{0.0} \\
EgoCogNav~\cite{qiu2026egocognav} & \taskscore{78.3}{0.7} & \taskscore{194.1}{2.0} & \taskscore{29.9}{0.1} & \taskscore{81.2}{0.2} & \taskscore{197.7}{0.6} & \taskscore{35.4}{0.1} & \taskscore{83.4}{0.1} & \taskscore{200.9}{0.6} & \taskscore{37.2}{0.0} \\
EgoNavFlow ($K=1$) & \taskscore{\textbf{64.2}}{0.3} & \taskscore{\textbf{159.7}}{0.9} & \taskscore{\textbf{25.6}}{0.2} & \taskscore{\textbf{72.2}}{0.3} & \taskscore{\textbf{176.4}}{0.8} & \taskscore{\textbf{33.0}}{0.1} & \taskscore{\textbf{74.9}}{0.5} & \taskscore{\textbf{183.0}}{1.0} & \taskscore{\textbf{34.5}}{0.1} \\
\midrule
EgoNavFlow ($K=3$) & \taskscore{45.1}{0.5} & \taskscore{105.5}{1.4} & \taskscore{19.8}{0.2} & \taskscore{51.0}{0.3} & \taskscore{116.6}{1.0} & \taskscore{25.4}{0.1} & \taskscore{51.9}{0.4} & \taskscore{117.9}{0.8} & \taskscore{26.4}{0.2} \\
EgoNavFlow ($K=5$) & \taskscore{39.7}{0.1} & \taskscore{89.3}{1.1} & \taskscore{18.4}{0.1} & \taskscore{44.6}{0.3} & \taskscore{97.7}{0.9} & \taskscore{23.4}{0.1} & \taskscore{45.3}{0.3} & \taskscore{98.4}{0.9} & \taskscore{24.2}{0.1} \\
\bottomrule
\end{tabular*}
\endgroup
\end{table*}

\section{Probing the Recurrent State}
\label{supp:probe}
We fit a linear classifier for task categories (Navigation, Room Search, and Object Search) and a ridge regressor for observer-rated uncertainty using frozen GRU states from Recurrent and both controls. The uncertainty target averages ratings over the current 2\,s window and three annotators (1: uncertain; 5: certain). 

Table~\ref{tab:state_probe_full} shows that retaining history improves task classification and correlations with uncertainty ratings over both controls, suggesting that task- and behavior-related information is more readily decoded from the accumulated state. 

\begin{table}[!htbp]
\centering
\caption{\textbf{Additional linear-probing results.} Probes use frozen hidden states. Values report mean $\pm$ standard deviation over three seeds.}
\label{tab:state_probe_full}
\begingroup
\small
\renewcommand{\arraystretch}{1.1}
\def\probevalue#1#2{\ensuremath{#1}\,{\scriptsize\ensuremath{\pm #2}}}

\begin{minipage}[t]{0.41\linewidth}
    \vspace{0pt}
    \centering
    \textbf{(a) Task classification (\%).}\par\smallskip
    \setlength{\tabcolsep}{3pt}
    \begin{tabular}{@{}lccc@{}}
        \toprule
        State & Acc. $\uparrow$ & Bal. Acc. $\uparrow$ & Macro-F1 $\uparrow$ \\
        \midrule
        No history
        & \probevalue{45.1}{1.2}
        & \probevalue{48.3}{1.1}
        & \probevalue{43.4}{1.1} \\
        Recurrent
        & \probevalue{\mathbf{54.6}}{1.9}
        & \probevalue{\mathbf{56.9}}{1.4}
        & \probevalue{\mathbf{52.2}}{1.7} \\
        \shortstack[l]{Test-time\\reset}
        & \probevalue{42.0}{1.2}
        & \probevalue{46.3}{1.5}
        & \probevalue{40.8}{1.2} \\
        \bottomrule
    \end{tabular}
\end{minipage}\hfill
\begin{minipage}[t]{0.57\linewidth}
    \vspace{0pt}
    \centering
    \textbf{(b) Uncertainty.}\par\smallskip
    \setlength{\tabcolsep}{2pt}
    \begin{tabular}{@{}lccccc@{}}
        \toprule
        State & MAE $\downarrow$ & RMSE $\downarrow$ & $\rho$ $\uparrow$ & $R^2$ $\uparrow$ & CCC $\uparrow$ \\
        \midrule
        No history
        & \probevalue{0.40}{0.01}
        & \probevalue{0.53}{0.01}
        & \probevalue{0.56}{0.02}
        & \probevalue{0.31}{0.04}
        & \probevalue{0.51}{0.03} \\
        Recurrent
        & \probevalue{\mathbf{0.38}}{0.01}
        & \probevalue{\mathbf{0.49}}{0.01}
        & \probevalue{\mathbf{0.63}}{0.01}
        & \probevalue{\mathbf{0.40}}{0.02}
        & \probevalue{\mathbf{0.59}}{0.01} \\
        \shortstack[l]{Test-time\\reset}
        & \probevalue{0.41}{0.01}
        & \probevalue{0.53}{0.01}
        & \probevalue{0.53}{0.03}
        & \probevalue{0.29}{0.01}
        & \probevalue{0.48}{0.02} \\
        \bottomrule
    \end{tabular}
\end{minipage}

\par\smallskip
\begin{minipage}{\linewidth}
    \footnotesize
    Bal. Acc. is the mean recall across the three task classes. Ratings use the original 1--5 scale (1: uncertain; 5: certain); MAE and RMSE are in these units. $\rho$: Spearman correlation; CCC: concordance correlation coefficient.
\end{minipage}
\endgroup
\end{table}

\section{Additional Qualitative Results}
\label{supp:additional_qualitative}
\begin{figure}[t]
    \centering
    \includegraphics[width=\linewidth]{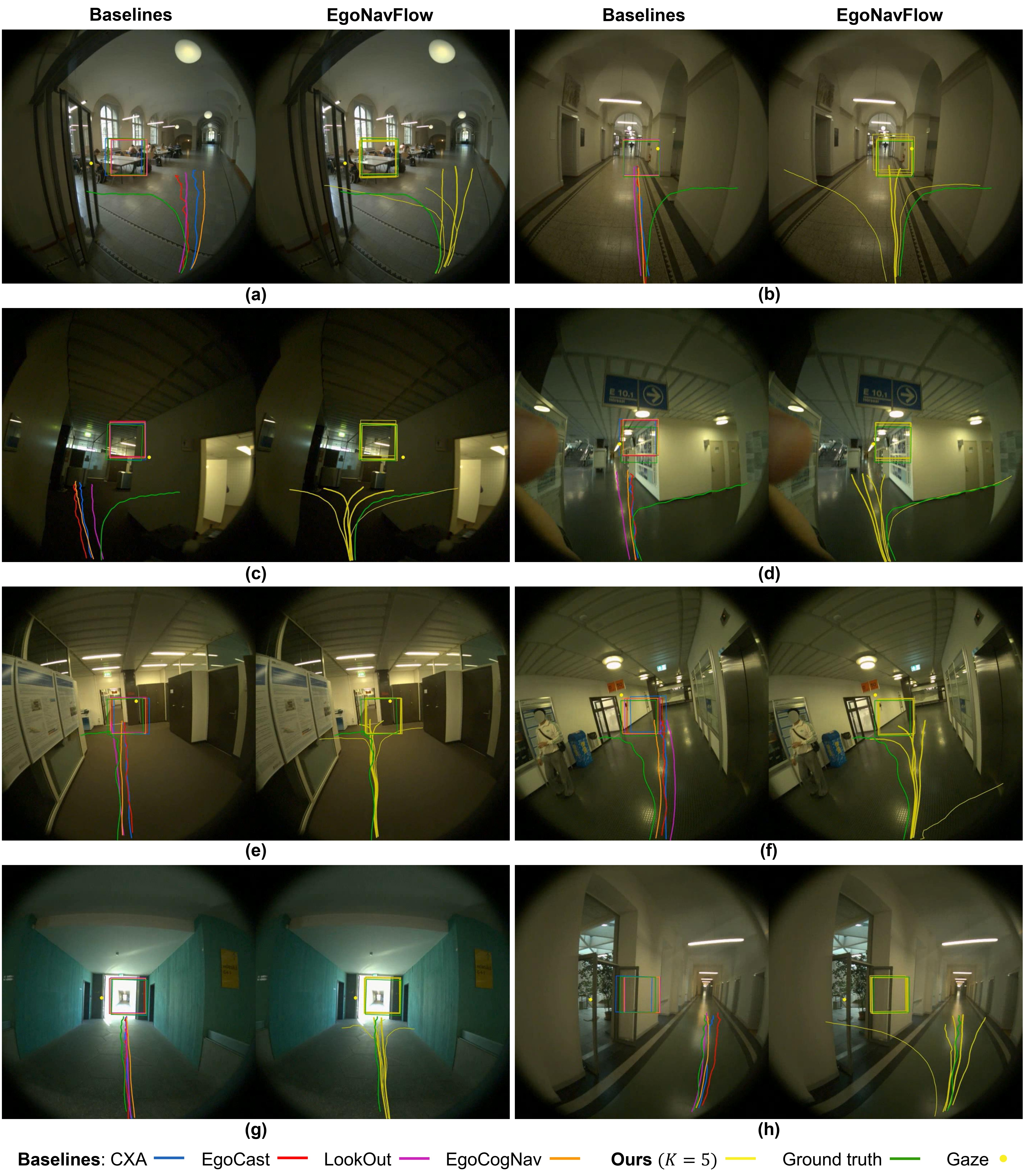}
    \caption{\textbf{Additional qualitative comparisons.} Single-output baselines (left) and EgoNavFlow with $K=5$ representative predictions (right) are shown at matched prediction times. Boxes indicate head orientations, with colors matching the corresponding trajectories.}
    \label{fig:additional_qualitative}
\end{figure}

Fig.~\ref{fig:additional_qualitative} presents additional comparisons across indoor scenes in EIW. EgoNavFlow generates alternative future head poses, including forward continuations and turns toward visible doorways or adjoining corridors. In several examples, these candidates include closer matches to the observed future than the single-output baseline predictions. These examples illustrate the value of representing alternative motion continuations during indoor wayfinding, complementing the quantitative and distributional evaluations.

\end{document}